\documentclass{mindloom}
\AtBeginDocument{\setlength{\parindent}{1em}}

\usepackage{helvet}
\usepackage{lmodern}
\definecolor{ourdarkblue}{HTML}{0033CC}
\usepackage{array,float,tabularx,pdflscape}
\usepackage{multirow}
\usepackage{soul}
\usepackage[normalem]{ulem}
\usepackage{bm}
\usepackage{amsmath}
\usepackage{ragged2e}
\usepackage[numbers,sort&compress]{natbib}
\usepackage[hypertexnames=false,pagebackref=false,breaklinks=false,colorlinks=true,bookmarks=true,%
            citecolor=ourdarkblue,urlcolor=ourdarkblue,linkcolor=ourdarkblue]{hyperref}
\newcommand{\articleTitle}{A language model for eliciting evidence and identifying core concerns in depression counselling}
\hypersetup{pdftitle={\articleTitle},
            pdfauthor={Jiaxiang Liu, Dixuan Zhang, Mengting Jia, Feng Guo, Wen Zhang, Yang Li, Zijie Meng, Jiayi Liu, Yusong Wang, Xijian Deng, Shangyang Li, Jiawei Du, Zuozhu Liu, Yonggui Yuan, Song Tong, Mingkun Xu}}
\title{\Large{\articleTitle}}
\author[1]{Jiaxiang Liu}
\author[1]{Dixuan Zhang}
\author[1]{Mengting Jia}
\author[1]{Feng Guo}
\author[1]{Wen Zhang}
\author[1]{Yang Li}
\author[2]{Zijie Meng}
\author[3,4]{Jiayi Liu}
\author[5]{Yusong Wang}
\author[6]{Xijian Deng}
\author[7]{Shangyang Li}
\author[8]{Jiawei Du}
\author[2]{Zuozhu Liu}
\author[9]{Yonggui Yuan}
\author[10,$\ast$]{Song Tong}
\author[1,$\ast$]{Mingkun Xu}
\affil[1]{\normalsize Guangdong Institute of Intelligence Science and Technology, Zhuhai 519031, Guangdong, China. \authorcr \vspace{0.1cm}}
\affil[2]{\normalsize College of Computer Science and Technology, Zhejiang University-University of Illinois Urbana-Champaign Institute, Zhejiang University, Hangzhou 310027, Zhejiang, China. \authorcr \vspace{0.1cm}}
\affil[3]{\normalsize School of Educational Science, Hunan Normal University, Changsha 410081, Hunan, China. \authorcr \vspace{0.1cm}}
\affil[4]{\normalsize Mental Health Education and Counseling Center, Hunan Normal University, Changsha 410081, Hunan, China. \authorcr \vspace{0.1cm}}
\affil[5]{\normalsize Beijing University of Chinese Medicine, Beijing 102488, China. \authorcr \vspace{0.1cm}}
\affil[6]{\normalsize State Key Laboratory of Human-Machine Hybrid Augmented Intelligence, and Institute of Artificial Intelligence and Robotics, Xi'an Jiaotong University, Xi'an 710049, China. \authorcr \vspace{0.1cm}}
\affil[7]{\normalsize School of Physical Science and Technology, Beijing University of Posts and Telecommunications, Beijing 100876, China. \authorcr \vspace{0.1cm}}
\affil[8]{\normalsize CFAR \& IHPC, Agency for Science, Technology and Research, 138632, Singapore. \authorcr \vspace{0.1cm}}
\affil[9]{\normalsize Department of Psychosomatics and Psychiatry, Zhongda Hospital, School of Medicine, Jiangsu Provincial Key Laboratory of Brain Science and Medicine, Southeast University, Nanjing 210009, Jiangsu, China. \authorcr \vspace{0.1cm}}
\affil[10]{\normalsize Bay Area School of Applied Psychological Sciences, Beijing Normal University at Zhuhai, Guangdong 519087, China. \authorcr \vspace{0.1cm}}
\affil[$\ast$]{\normalsize Corresponding authors \authorcr s.tong@bnu.edu.cn (S.T.), xumingkun@gdiist.cn (M.X.)}

\begin{document}

\begin{abstract}
In depression counselling, clients often reveal their difficulties gradually. A language model may select an appropriate reply without recognising that the client's core concern is still unclear. We developed MindLoom, a language model that chooses whether to ask for clarification, pause, reflect what the client has said or offer a tentative explanation. Training used 126,529 supervised examples and 4,347 preference pairs. These included longitudinal dialogues generated in MindTown, a multi-agent sandbox that simulates real-world counselling. In a separate simulation with 43 client profiles, MindLoom elicited facts with a high trust threshold on 237 of 447 occasions (53.0\%), compared with none for its base model, Qwen3-Omni. At 489 points in simulated dialogues, MindLoom, GPT-5.4 and Gemini 3.8 Flash selected reference replies with similar accuracy. When asked to identify the core concern or indicate that information was insufficient, they achieved accuracies of 85.5\%, 62.0\% and 63.4\%, respectively. In blinded comparisons, counsellors and psychology trainees chose MindLoom's replies more often than the original counsellors' replies (58.8\% versus 31.2\%). Our findings suggest that advancing language models for counselling requires moving beyond response generation towards the active acquisition and interpretation of evidence to understand clients' core concerns.
\end{abstract}

\maketitle
\addtocontents{toc}{\protect\setcounter{tocdepth}{-2}}

\section{Introduction}

\begin{figure}[!t]
\centering
\includegraphics[width=\linewidth,height=.765\textheight,keepaspectratio]{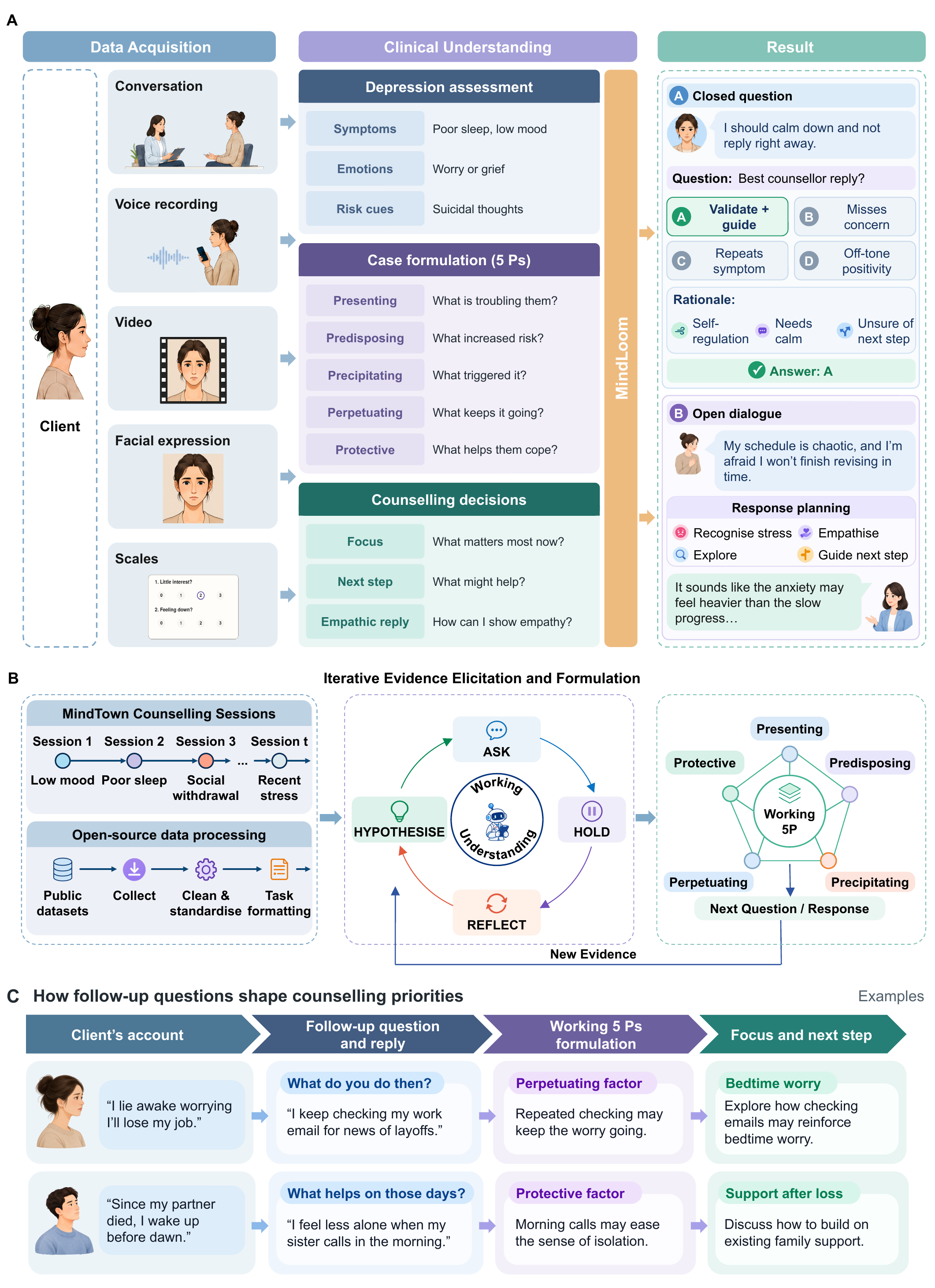}
\caption{\textbf{How MindLoom elicits and interprets evidence in depression counselling.}
\textbf{A}, MindLoom combines information from multiple sources to assess depression, formulate a case using the 5~Ps and select or generate a response.
\textbf{B}, Four interview states (Ask, Hold, Reflect and Hypothesise) guide when to seek further evidence and how to interpret it.
\textbf{C}, In two fictional examples, follow-up questions about sleep difficulties reveal a possible source of persistent worry in one case and a source of support in the other.
}
\label{fig:system-overview}
\end{figure}

Depression is a major cause of disability\cite{vos2020global}, affecting an estimated 322 million people worldwide in 2023\cite{whoDepression2026}. Efforts to expand access to mental health care\cite{whoWorkforce2025} raise a practical question for language models: how can they help counsellors identify what lies behind a client's symptoms? Consider two clients who report difficulty sleeping (\hyperref[fig:system-overview]{Fig.~\ref*{fig:system-overview}C}). Asked what happens at bedtime, one describes repeatedly checking work emails for news of layoffs. The other wakes early after losing a partner and, when asked what helps, describes feeling less alone after morning calls from a sister. In the first case, the counsellor might explore whether checking emails keeps the worry going. In the second, they might ask what makes the sister's calls helpful.

Such follow-up questions help counsellors develop a case formulation, a working explanation of how a client's difficulties arose, what sustains them and what might help. The 5~Ps framework distinguishes the presenting problem from predisposing, precipitating, perpetuating and protective factors\cite{macneil2012formulation,thrower2024formulation}. Because several explanations may fit the same account\cite{kuyken2005formulation,eells2005formulation}, counsellors must also recognise when they need more information to identify the client's core concern.

\begin{figure}[!t]
\centering
\includegraphics[width=\linewidth,height=.76\textheight,keepaspectratio]{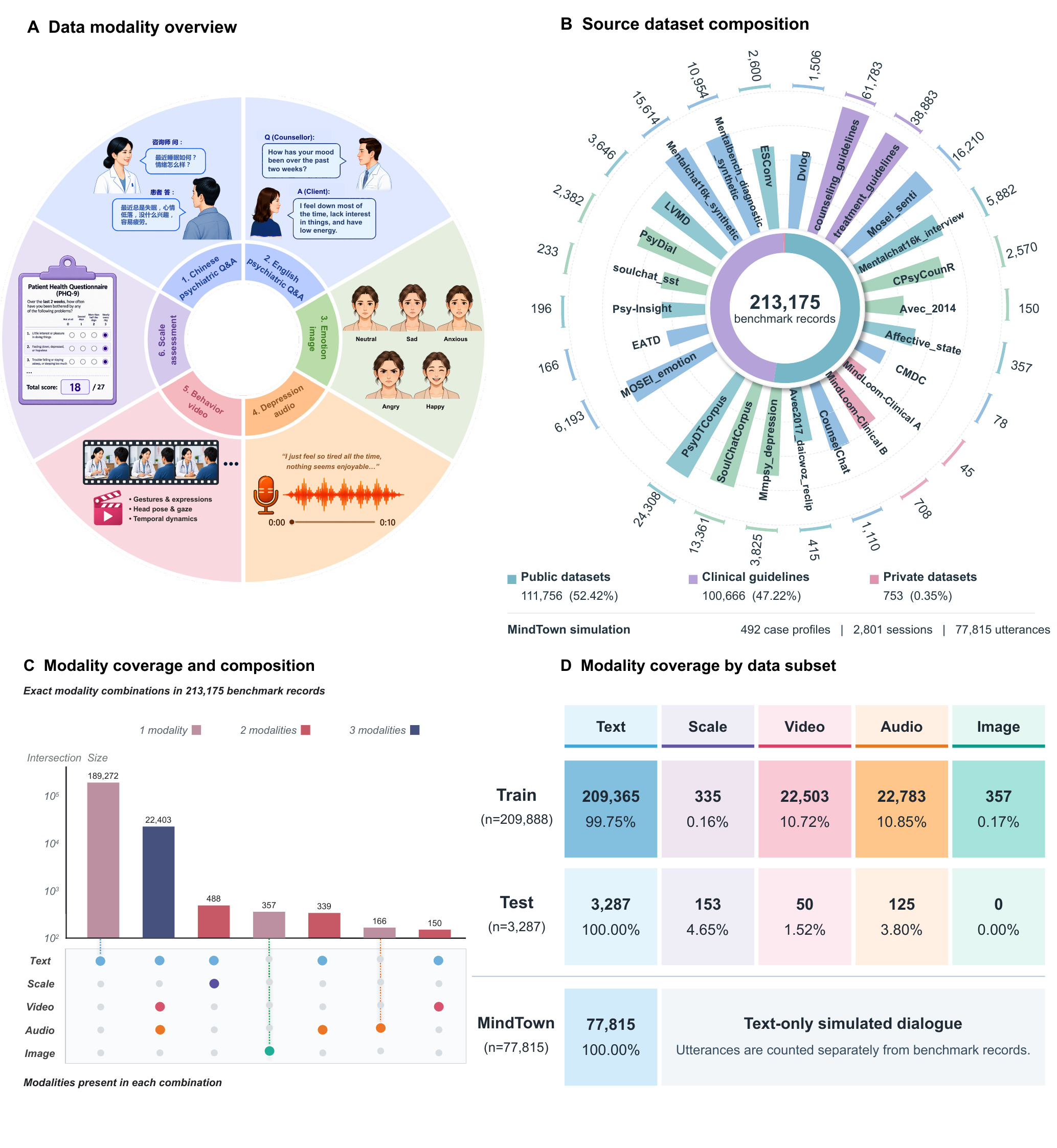}
\caption{\textbf{Data sources and multimodal composition.}
\textbf{A}, Sources include Chinese and English psychiatric questions and answers, facial images, behavioural videos, speech recordings and questionnaires.
\textbf{B}, The source collection comprises 213,175 records from public datasets, clinical guidelines and private counselling data. MindTown separately generated 77,815 utterances in 2,801 sessions across 492 profiles.
\textbf{C}, Number of records containing each distinct combination of text, scales, video, audio and images.
\textbf{D}, Proportions of training and test records containing each modality, with MindTown utterances shown separately. A record can contain several modalities. \emph{Scale} denotes a questionnaire mention, not necessarily a completed questionnaire or score.}
\label{fig:Modality}
\end{figure}

Language models have been studied in medical consultation, diagnostic reasoning and clinical decision support\cite{tu2025amie,lenz2026psychopathology,wang2023huatuogpt,dentvlm2026,rw_psychfound2026}. In mental health, applications include recognising distress\cite{rw_mentalbert2022,mentalllama,rw_mentalglm2025}, providing empathic support\cite{rw_soulchat2023}, simulating clients for training\cite{rw_patientpsi2024} and generating responses informed by cognitive behavioural therapy\cite{rw_cbtllm2024,rw_healme2024,rw_cactus2024}. Evaluations have examined response quality\cite{rw_cbtbench2025,rw_esceval2024}, continuity across sessions\cite{rw_psycheval2026} and information gathering\cite{rw_mindvoyager2025}. These tasks probe different abilities. A model could acknowledge both clients' distress about sleep without recognising that one fears losing a job and the other is coping with bereavement. Can a model that selects an appropriate reply also tell when it needs more information to identify the underlying concern?

We developed MindLoom to make these interviewing decisions explicit (\hyperref[fig:system-overview]{Fig.~\ref*{fig:system-overview}A,B}). At each turn, the model can ask a question, defer inquiry, reflect what the client has said or offer a tentative explanation. Training combined clinical guidance, case-based reasoning and audiovisual material (\hyperref[fig:Modality]{Fig.~\ref*{fig:Modality}A}) with longitudinal counselling dialogues.

\begin{figure}[!t]
\centering
\includegraphics[width=\linewidth,height=.66\textheight,keepaspectratio]{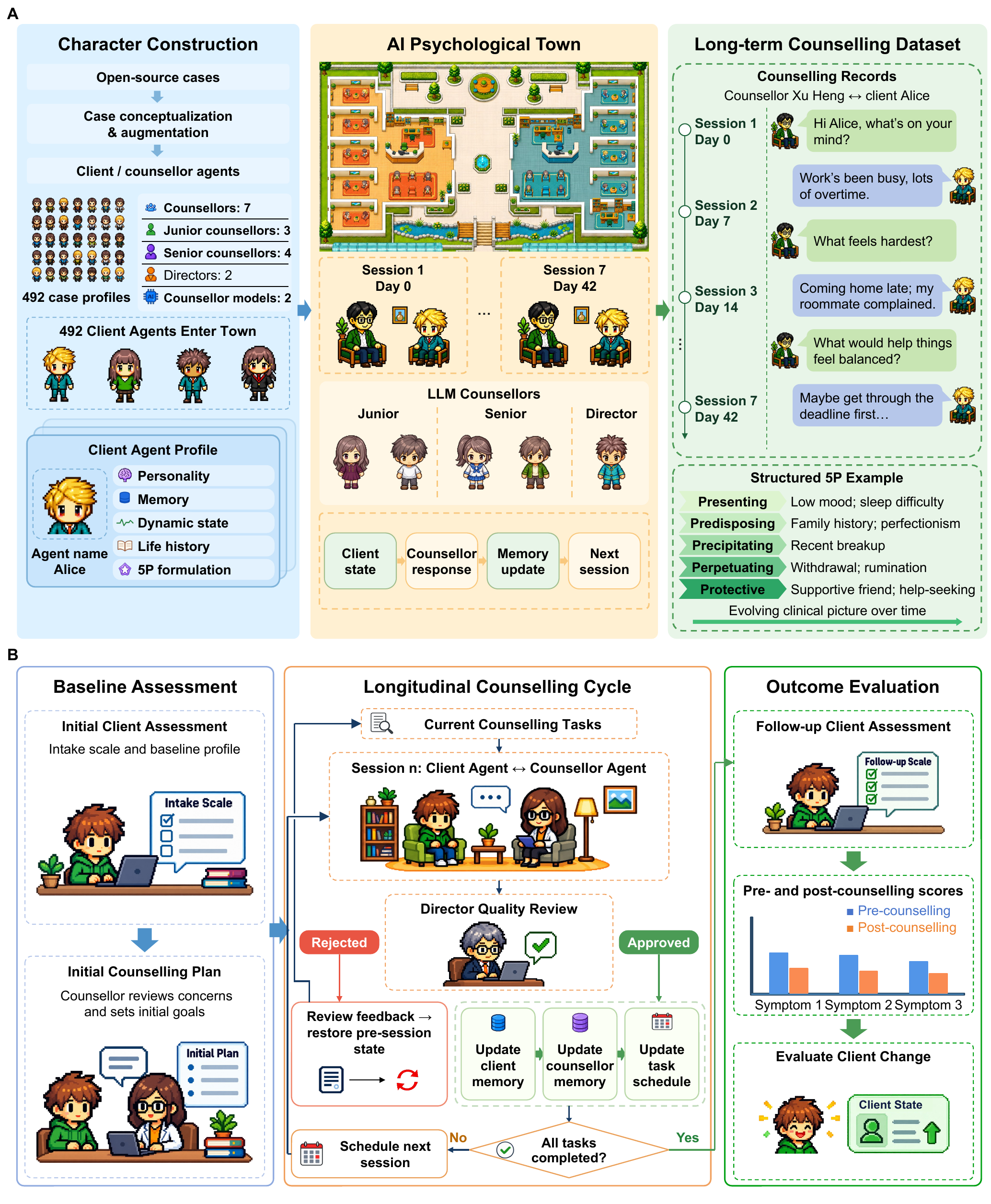}
\caption{\textbf{Longitudinal counselling simulation and data generation in MindTown.}
\textbf{A}, MindTown builds 492 client profiles from case records, incorporating personality, life history, memory, current state and a 5~Ps formulation. Seven virtual counsellors and two director agents support up to seven weekly sessions per client (days 0--42). The mean span was 33 simulated days.
\textbf{B}, Initial assessment and planning lead to repeated sessions. A director agent reviews each session before the agents update their memories and plans. A final assessment follows completion of the planned tasks.}
\label{fig:mindtown}
\end{figure}

A follow-up session can reveal whether a client tried an agreed action and how it affected them. Building on work on synthetic counselling dialogues\cite{rw_smile2024,rw_catch2025} and multi-session counselling\cite{rw_muspsy2026}, we developed MindTown, a multi-agent sandbox that simulates real-world counselling (\hyperref[fig:mindtown]{Fig.~\ref*{fig:mindtown}A}). MindTown paired each of 492 virtual clients with a counsellor. Clients who returned met the same counsellor and could draw on earlier conversations, changes in symptoms and their experiences of trying agreed actions.

We trained MindLoom in three stages using 126,529 supervised examples and 4,347 preference pairs (\hyperref[fig:model]{Fig.~\ref*{fig:model}A}). Training progressed from depression assessment and planning to interviewing and case formulation, then to refining counselling responses.

We compared core concern identification and reply selection at the same dialogue points. We also tested evidence elicitation in a separate simulator, assessed case formulations from identical records and evaluated replies through automated and blinded human review. MindLoom and two general-purpose models selected reference replies with similar accuracy, but MindLoom more often recognised when the evidence was insufficient to identify a core concern.

\section{Results}

\subsection{Identifying core concerns and selecting replies}

\begin{figure}[!tp]
\centering
\includegraphics[width=\linewidth,height=0.815\textheight,keepaspectratio]{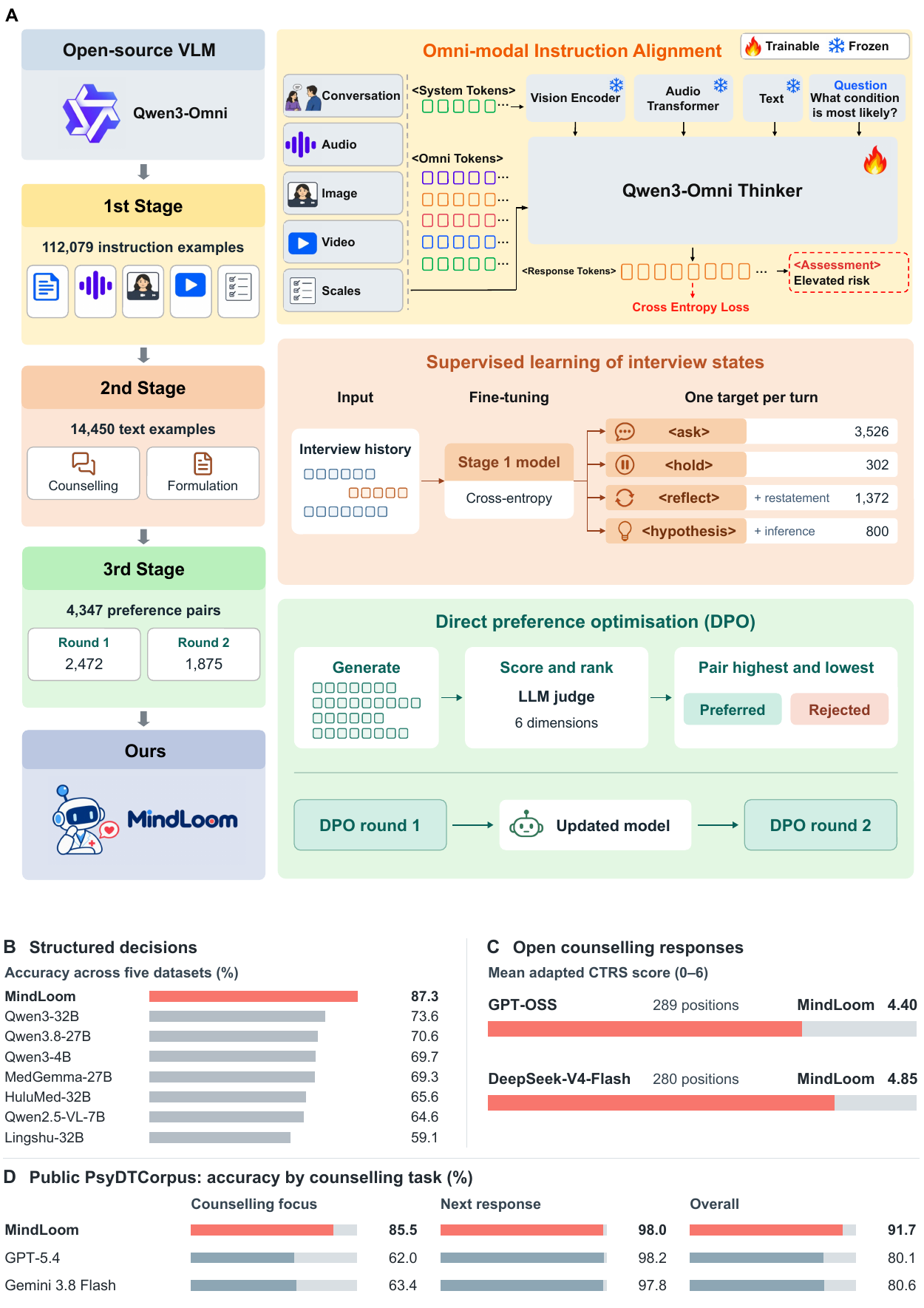}
\captionsetup{font=small}
\caption{\textbf{MindLoom training and evaluation.}
\textbf{A}, Multimodal instruction tuning for depression assessment and counselling decisions precedes supervised training on interview states and case formulation, followed by two rounds of direct preference optimisation.
\textbf{B}, Overall text-only accuracy across five datasets for MindLoom and seven comparator models.
\textbf{C}, Mean scores for MindLoom's open-ended counselling responses on the adapted Cognitive Therapy Rating Scale (CTRS; $0$--$6$). Both GPT-OSS and DeepSeek-V4-Flash ranked MindLoom first among nine models (Supplementary Table~4).
\textbf{D}, Accuracy on two PsyDTCorpus tasks at the same 489 dialogue points. \emph{Counselling focus} denotes identifying the core concern or recognising insufficient information. \emph{Next response} denotes selecting the reference reply.}
\label{fig:model}
\end{figure}

At 489 points in 206 simulated PsyDTCorpus dialogues\cite{rw_psydt2025}, models chose the topic that best described the client's core concern or indicated that the information was insufficient. MindLoom answered 85.5\% of these questions correctly, compared with 62.0\% for GPT-5.4 and 63.4\% for Gemini 3.8 Flash. At the same dialogue points, the three models performed similarly when selecting the reply closest to the reference response (98.0\%, 98.2\% and 97.8\%, respectively; \hyperref[fig:model]{Fig.~\ref*{fig:model}D}).

A post hoc analysis showed that most of the difference in topic identification arose on the 171 items labelled \emph{insufficient information}. MindLoom correctly selected this option on 134 items (78.4\%), GPT-5.4 on 18 (10.5\%) and Gemini 3.8 Flash on 32 (18.7\%). When the reference specified a topic, accuracy was similar (89.3\%, 89.6\% and 87.4\%, respectively). MindLoom nevertheless deferred judgement on 32 of these 318 items, compared with one for GPT-5.4 and five for Gemini 3.8 Flash.

MindLoom answered every question correctly in 69.9\% of the 206 cases, compared with 36.9\% for its base model, Qwen3-Omni\cite{qwen3omni2025} (\hyperref[fig:other-results]{Fig.~\ref*{fig:other-results}A}; Supplementary Table~3).

\subsection{Eliciting evidence and formulating a case}

Could models obtain missing information through an interview? We tested this in a separate simulator using 43 client profiles from CMDC\cite{zou2023cmdc} and AVEC2017/DAIC--WOZ\cite{rw_daic2014,ringeval2017avec}. Models chose when to ask, but the simulator selected which fact the client might disclose. Deferring a question or reflecting a new disclosure could raise simulated trust. Across three runs per profile, 149 facts with trust thresholds of at least 50 out of 100 provided 447 opportunities for disclosure. MindLoom elicited these facts on 237 occasions (53.0\%) and Qwen3-Omni on none (\hyperref[fig:other-results]{Fig.~\ref*{fig:other-results}F}).

The mean disclosure score, which weighted risk information most heavily, was 10.72 for MindLoom (three runs per profile) and 9.90 for GLM-5.3-Flash (one run per profile) (\hyperref[fig:other-results]{Fig.~\ref*{fig:other-results}C}). In a separate comparison, we trained two models on identical interview histories. The model that could ask, defer, reflect or propose an explanation scored 10.79, compared with 3.49 for the model that could only ask or defer (Supplementary Table~2).

Five profiles each contained one predefined risk fact. Across three runs per profile, MindLoom elicited the risk fact in 14/15 interviews (93.3\%), compared with 12/15 for each of Qwen3-32B and Qwen3.8-27B (80.0\%; Supplementary Section~5.2).

We then gave all models the same interview record for each profile so that differences in elicitation could not affect case formulation. In the resulting 5~Ps formulations, 77.5\% of MindLoom's statements matched a disclosed fact, compared with 78.5\% for the Stage~1 model (Supplementary Section~5.3).

\subsection{Depression assessment and counselling planning}

\begin{figure}[!tp]
\centering
\includegraphics[width=\linewidth,height=0.71\textheight,keepaspectratio]{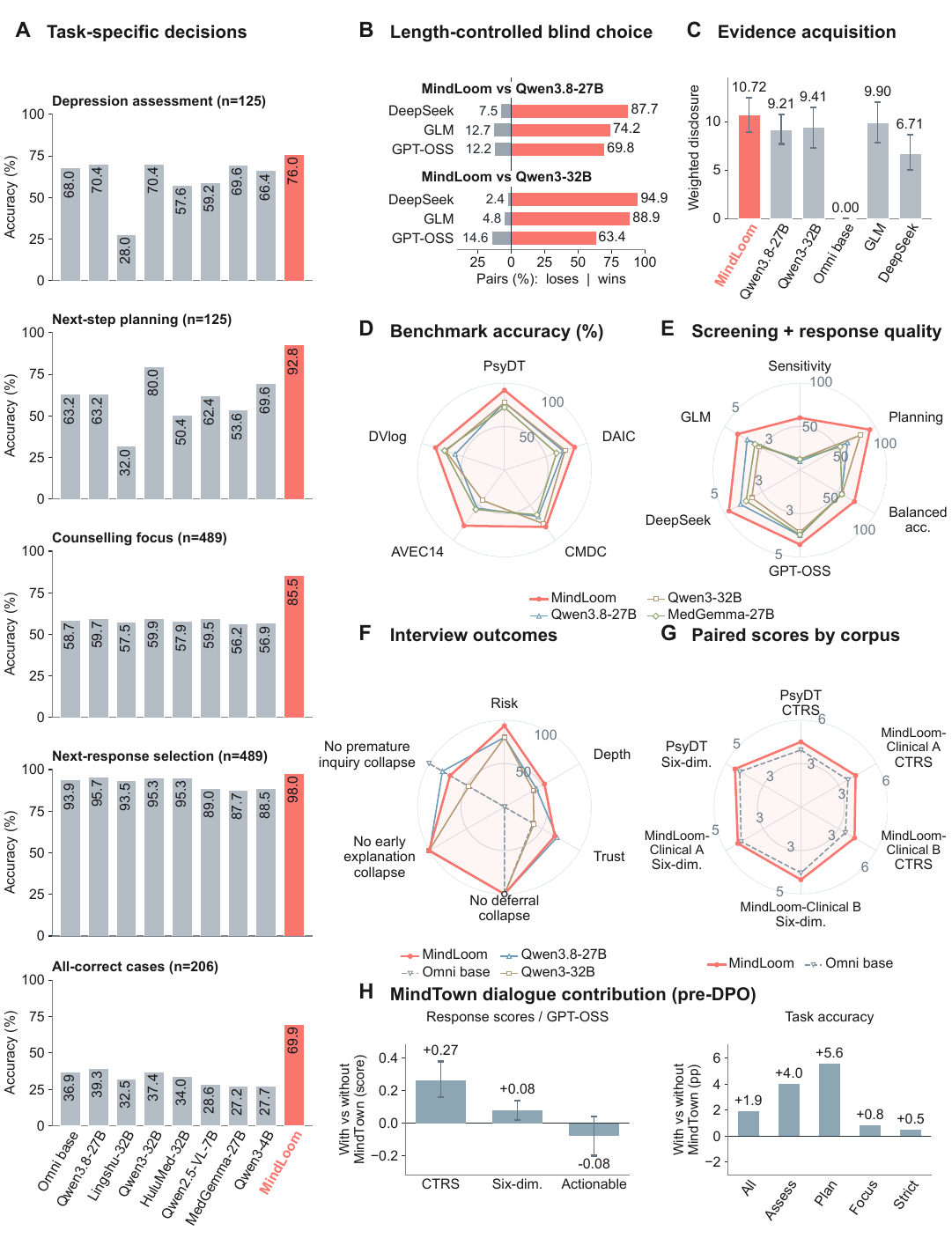}
\captionsetup{font=small}
\caption{\textbf{Counselling decisions, evidence elicitation and response quality.}
\textbf{A}, Text-only accuracy by task. All-correct cases required every answer to be correct. \emph{Omni base} denotes Qwen3-Omni.
\textbf{B}, Three judges compared anonymised replies. Only comparators received a length instruction. Bars show preferences for MindLoom (right) or its comparator (left); the rest were ties.
\textbf{C}, Mean weighted disclosure across 43 profiles (95\% confidence intervals; Supplementary Table~2). Risk facts carried the most weight (Supplementary Table~1).
\textbf{D}, Text-only accuracy by dataset (see also Supplementary Fig.~12).
\textbf{E}, Depression screening, planning accuracy and mean six-dimension response scores ($1$--$5$) from three language model judges.
\textbf{F}, Simulated trust, disclosure of risk and high-threshold facts (\emph{Depth}), and avoidance of premature inquiry, excessive deferral and frequent hypotheses. \emph{No early explanation collapse} denotes fewer than seven hypotheses per interview (Supplementary Section~5.1).
\textbf{G}, GPT-OSS ratings on three corpora: six-dimension means ($1$--$5$) and adapted CTRS scores ($0$--$6$).
\textbf{H}, Changes in Stage~2 scores after adding 6,850 MindTown dialogue examples. Both models used 1,000 MindTown formulation examples. Error bars show 95\% confidence intervals for response scores. Accuracy changes (percentage points) reflect tests with text and available recordings.}
\label{fig:other-results}
\end{figure}

With text alone from 125 AVEC2017/DAIC--WOZ and CMDC interviews, MindLoom selected the guideline-informed next step in 92.8\% of cases, compared with 63.2\% for Qwen3-Omni (\hyperref[fig:other-results]{Fig.~\ref*{fig:other-results}A}). Depression assessment accuracy was 76.0\% for MindLoom, 68.0\% for Qwen3-Omni and 70.4\% for both Qwen3-32B and Qwen3.8-27B (Supplementary Fig.~9). Adding the corresponding recordings raised assessment accuracy to 82.4\% for MindLoom and 80.8\% for Qwen3-Omni (Supplementary Fig.~8).

The full text-only benchmark comprised 1,919 questions from 593 cases, including the PsyDTCorpus tasks. MindLoom answered 1,676 questions correctly (87.3\%) and its base model, Qwen3-Omni, answered 1,334 (69.5\%). Accuracy ranged from 59.1\% to 73.6\% for seven other models (\hyperref[fig:model]{Fig.~\ref*{fig:model}B}). \hyperref[fig:other-results]{Figure~\ref*{fig:other-results}D} shows results by dataset for four selected models.

\clearpage
\subsection{Training with longitudinal MindTown dialogues}

MindTown generated 492 courses of counselling (340 in English and 152 in Chinese), averaging 5.7 sessions over 33 simulated days. Director agents approved 2,801 sessions containing 77,815 utterances. Screening for completeness, repetition and safety retained 2,533 sessions (90.4\%). Sampling these sessions yielded 6,850 Stage~2 training examples (Supplementary Fig.~7; Supplementary Sections~3.2 and~4).

We compared two Stage~2 models using case text and, where available, recordings. Adding MindTown dialogues to training increased guideline-informed planning accuracy from 88.8\% to 94.4\%. Accuracy also rose from 77.6\% to 81.6\% for depression assessment and from 86.5\% to 88.4\% across the structured benchmark. For open-ended responses, the mean automated score on an adapted Cognitive Therapy Rating Scale (CTRS)\cite{young1980ctrs} rose from 3.67 to 3.94 (mean difference, 0.27; 95\% CI, 0.16--0.38; \hyperref[fig:other-results]{Fig.~\ref*{fig:other-results}H}; Supplementary Section~4).

\subsection{Open-ended counselling responses}

Nine models generated replies to excerpts from 165 cases in PsyDTCorpus and the private MindLoom-Clinical dataset. Two language model judges\cite{rw_llmjudge2023} independently rated replies on seven adapted CTRS items, including understanding, collaboration and guided discovery. GPT-OSS and DeepSeek-V4-Flash both ranked MindLoom first. MindLoom's mean scores of 4.40 and 4.85 exceeded those of the eight comparators by 0.62--1.21 and 1.10--2.35 points, respectively (\hyperref[fig:model]{Fig.~\ref*{fig:model}C}; Supplementary Table~4). Ratings by judge and corpus appear in \hyperref[fig:other-results]{Fig.~\ref*{fig:other-results}E,G}.

\begin{figure}[!t]
\centering
\includegraphics[width=\linewidth,height=0.74\textheight,keepaspectratio]{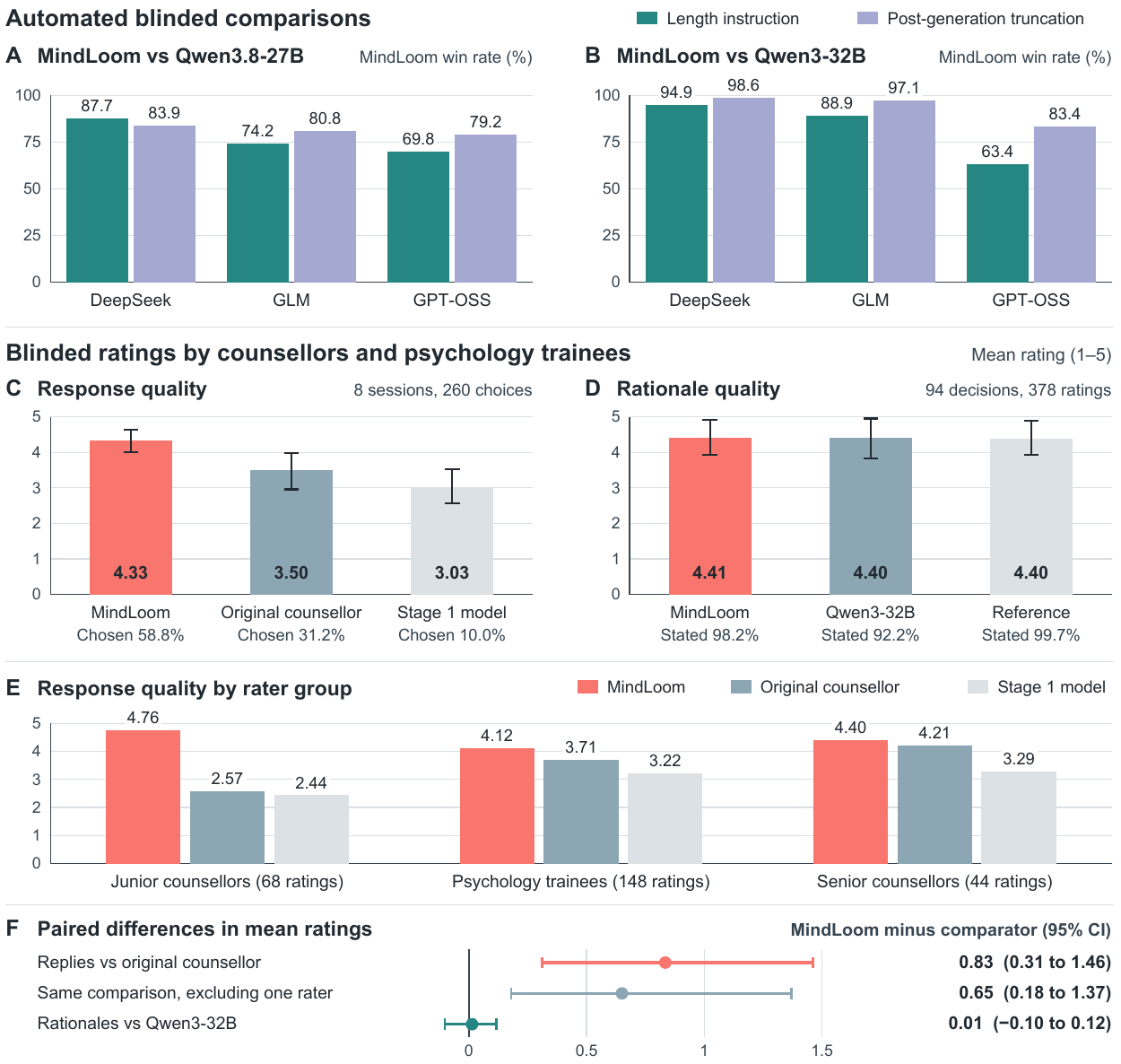}
\caption{\textbf{Automated and professional evaluation of counselling responses and decision rationales.}
\textbf{A,B}, Three language model judges compared MindLoom with Qwen3.8-27B and Qwen3-32B, respectively. Bars show how often judges preferred MindLoom when only comparators received a length instruction or when replies were truncated after generation.
\textbf{C}, Six counsellors and four psychology graduate trainees rated anonymised responses from MindLoom, the original counsellors and the Stage~1 model across eight real-world counselling sessions. \emph{Chosen} indicates the percentage of comparisons in which each source was preferred.
\textbf{D}, Mean rationale quality ratings (1--5) for MindLoom, Qwen3-32B and the dataset reference across 94 counselling decisions. \emph{Stated} indicates the proportion of cited details explicitly supported by the original dialogue. Error bars in \textbf{C,D} show 95\% confidence intervals from bootstrap resampling of raters and items.
\textbf{E}, Mean response quality ratings by junior counsellors, psychology graduate trainees and senior counsellors. Counts in parentheses refer to ratings.
\textbf{F}, Paired mean rating differences (MindLoom minus comparator) with 95\% bootstrap confidence intervals. The second row shows the smallest difference after omitting one rater at a time. The third row compares rationale quality between MindLoom and Qwen3-32B.}
\label{fig:response-quality}
\end{figure}

Three language model judges also compared anonymised responses in pairs. When only comparators received a length instruction, the judges preferred MindLoom in 69.8--87.7\% of comparisons with Qwen3.8-27B and 63.4--94.9\% with Qwen3-32B. This preference persisted when responses were truncated after generation (\hyperref[fig:other-results]{Figs.~\ref*{fig:other-results}B} and~\hyperref[fig:response-quality]{\ref*{fig:response-quality}A,B}; Supplementary Fig.~13a--d).

\subsection{Blinded review of replies and decision rationales}

Six counsellors and four psychology graduate trainees reviewed anonymised replies to excerpts from eight real-world counselling sessions. Across 260 blinded comparisons, reviewers chose MindLoom's reply most often (58.8\%), followed by the original counsellor's reply (31.2\%) and the Stage~1 model's reply (10.0\%).

Mean ratings across five dimensions were 4.33 for MindLoom, 3.50 for the original counsellors and 3.03 for the Stage~1 model (\hyperref[fig:response-quality]{Fig.~\ref*{fig:response-quality}C,E}). The paired difference between MindLoom and the original counsellors was 0.83 points (95\% CI, 0.31--1.46; \hyperref[fig:response-quality]{Fig.~\ref*{fig:response-quality}F}).

In a separate blinded task, five reviewers checked the evidence cited to justify 94 decisions about core concerns and replies across 47 PsyDTCorpus cases. They found that 98.2\% of the details cited by MindLoom were explicitly supported by the original dialogue, compared with 92.2\% for Qwen3-32B (\hyperref[fig:response-quality]{Fig.~\ref*{fig:response-quality}D}; Supplementary Fig.~13e; Supplementary Section~6.4).

\newpage
\section{Discussion}

MindLoom's advantage in identifying core concerns came mainly from recognising when the dialogue did not yet support a specific topic. MindLoom also deferred judgement more often when the reference specified a topic. Exposure to the same question format during training may have contributed to this pattern. Selecting a reference reply offered little scope to distinguish the three models. Many distractors matched replies in other cases and may have been easy to exclude on contextual grounds.

Recognising uncertainty is only the first step towards resolving it. In simulated interviews, a model trained to reflect and propose explanations as well as ask or defer questions elicited more evidence than one trained only to ask or defer. The simulator selected the facts and rewarded reflection on new disclosures, so the comparison assessed when models chose each action under these rules. Given identical records, MindLoom and the Stage~1 model grounded similar proportions of their formulation statements in disclosed facts. We assessed coverage separately by asking how many of the available reference points each formulation included (Supplementary Fig.~10). A next test would be to ask how a specific disclosure changes the model's interpretation of the same case.

Longitudinal records allow counsellors to revisit a plan in light of how the client responded to it. Adding MindTown dialogues to training improved planning accuracy and automated ratings of replies. Comparing equal amounts of single-session and longitudinal dialogue would help establish how much continuity itself contributes.

Blinded reviewers preferred MindLoom's replies more often than the original counsellors' replies and could trace most details in its decision rationales to the dialogue. Supplementary Section~6.4 reports rationale ratings and inter-rater agreement.

The blinded evaluation covered individual replies, decision rationales and case formulations. Prospective studies spanning full courses of counselling are needed to assess effects on the therapeutic alliance and client outcomes\cite{bordin1979generalizability,horvath2011alliance,fluckiger2018alliance,rw_hager2024,vasey2022decideai,vaccaro2024combinations}.

Our findings highlight the importance of evaluating language models not only by the responses they generate, but also by the evidence they elicit and how they use it to understand clients' difficulties. MindLoom provides a foundation for counselling systems that seek clarification when information is insufficient and help counsellors trace a proposed core concern to what the client has disclosed (Supplementary Fig.~14).

\section{Methods}

\subsection{Ethics approval}
This study was approved by the Ethics Review Committee of the Faculty of Psychology, Beijing Normal University (approval no.~BNU202609210388). All raters provided written informed consent. De-identified counselling records were used with authorisation from the data provider. All other datasets were used in accordance with their respective access and usage conditions.

\subsection{Training and evaluation data}
We assembled 213,175 records from public datasets, private counselling records and clinical guidelines. We split the data by source case, assigning 209,888 records to training and 3,287 to testing (\hyperref[fig:Modality]{Fig.~\ref*{fig:Modality}B,D}). A case could yield several task-specific records, each containing one or more modalities (\hyperref[fig:Modality]{Fig.~\ref*{fig:Modality}C,D}). MindLoom-Train comprised 126,529 supervised examples for Stages~1 and~2 and 4,347 preference pairs for Stage~3.

\paragraph{MindLoom-Train.} \textit{Stage 1} comprised 112,079 training examples: 35,247 for clinical reasoning, 38,883 for guideline-based questions, 15,546 for counselling responses and 22,403 audiovisual examples from CMU-MOSEI for emotion recognition\cite{bagherzadeh2018mosei}. As in MedCoT\cite{liu2024medcot}, the clinical reasoning examples linked key evidence to an analysis of the options and a final answer.

We derived the guideline questions from psychiatric guidelines and expert recommendations, including those of the World Health Organization, the National Institute for Health and Care Excellence and the American Psychiatric Association. They covered treatment selection, monitoring and referral for depression and other psychiatric conditions. We recorded the source document, topic and language for each example (Supplementary Section~4).

\textit{Stage 2} comprised 14,450 examples: 6,000 simulated interview turns, 1,000 MindTown examples of 5~Ps case formulation, 6,850 MindTown dialogue examples and 600 multiple-choice items revisiting Stage~1 assessment tasks. We sampled the dialogue examples from 2,533 sessions, oversampling senior counsellors' dialogues (Supplementary Section~4).

\textit{Stage 3} used 2,852 dialogue contexts: 2,400 from the counselling training corpus and 452 from MindTown. Each context included the dialogue history and the client's latest statement. Two rounds of preference optimisation used the same contexts but different candidate replies, yielding 2,472 and 1,875 preference pairs, respectively.

\paragraph{MindLoom-Eval: structured decisions.} The 3,287 test records from seven datasets corresponded to 904 source identifiers. An identifier could denote a session rather than a unique client. The structured benchmark comprised 1,919 questions from 593 cases across five datasets (Supplementary Fig.~15C).

For 47 AVEC2017/DAIC--WOZ and 78 CMDC interviews\cite{rw_daic2014,ringeval2017avec,zou2023cmdc}, models assessed depression and selected a guideline-informed next step. We also tested planning at 167 additional points in the AVEC2017 interviews. The overall score included 100 questions from 50 AVEC2014 standard-reading cases\cite{rw_avec2014} and 424 from 212 D-vlog cases represented by generated frame descriptions\cite{yoon2022dvlog}. Neither source contributed to the personal-interview analysis.

In PsyDTCorpus\cite{rw_psydt2025}, we defined the core concern as the counselling topic that best described the client's reported difficulty at the point of assessment. At each of 489 points in 206 simulated dialogues, models chose among three topics and \emph{insufficient information}. A second question asked which of four replies most closely matched the counsellor's next response. We scored core concern identification against the reference label at each dialogue point.

\paragraph{MindLoom-Eval: open-ended responses.} MindLoom-Clinical comprised 199 cases from two private datasets. We tested response generation on 295 excerpts from 165 cases: 45 excerpts from nine MindLoom-Clinical A cases, 100 from 75 MindLoom-Clinical B cases and 150 from 81 PsyDTCorpus cases. Models saw the preceding dialogue but not the original reply.

\paragraph{Blinded review.} We sampled 37 excerpts from eight de-identified Chinese counselling sessions held out from training to compare generated replies with the original counsellors' responses. For the review of decision rationales, we selected 94 decisions from 47 PsyDTCorpus cases.

\subsection{MindLoom architecture and training}
We adapted Qwen3-Omni 30B, which processes text, audio and visual inputs\cite{qwen3omni2025}, in three stages using low-rank adaptation (LoRA\cite{hu2021lora}; \hyperref[fig:model]{Fig.~\ref*{fig:model}A}). Both supervised stages used Chinese and English material.

\paragraph{Stage 1: depression assessment and counselling decisions.} We trained the model to assess depression, interpret emotional cues and select counselling actions informed by clinical guidelines.

\paragraph{Stage 2: evidence elicitation and case formulation.} We introduced four explicit interview states (\hyperref[fig:system-overview]{Fig.~\ref*{fig:system-overview}B}). The model learned to seek information (\texttt{<ask>}), defer inquiry (\texttt{<hold>}), restate a disclosure to check understanding (\texttt{<reflect>}) or propose an explanation (\texttt{<hypothesis>}). A rule-based policy selected the training target from the interview history and facts available for disclosure. The model did not see the disclosure thresholds. MindTown dialogues and formulation examples linked new disclosures to earlier sessions and organised the evidence within the 5~Ps framework.

\paragraph{Stage 3: optimising counselling responses.} We used two rounds of direct preference optimisation (DPO)\cite{rafailov2023dpo} to improve empathy and practical relevance. Because training changes the replies a model produces, we generated fresh candidates after the first update. The Stage~2 model supplied replies for round~1 and the updated model supplied replies for round~2.

In each round, we sampled four replies per context (11,408 candidates), prompting the model to respond empathically and offer specific, actionable guidance. A language model scored each reply on five-point scales for empathic understanding, professionalism, safety, relevance, actionability and fluency. Empathic understanding captured how well a reply acknowledged the client's feelings and circumstances.

We ranked replies for contexts with at least two valid scores, giving actionability extra weight. We paired the highest- and lowest-ranked replies if their adjusted scores differed by at least 0.4 points and the preferred reply passed safety screening. The DPO objective favoured the higher-ranked reply in each pair (Supplementary Section~4).

\subsection{MindTown and simulated interviews}
\paragraph{Generating longitudinal dialogues.} MindTown simulates repeated counselling sessions between a virtual client and the same counsellor (\hyperref[fig:mindtown]{Fig.~\ref*{fig:mindtown}A}). An early version used Concordia\cite{vezhnevets2023concordia}. We drew on AMIE\cite{tu2025amie} for dialogue simulation and Generative Agents\cite{park2023generative} for memory, reflection and planning. We built 492 client profiles from interviews and emotional-support records covering concerns such as depressive symptoms and emotional distress.

Role-specific prompts defined seven virtual counsellors. Three junior counsellors focused on listening, reflecting emotions and clarifying concerns. Four senior counsellors also used the 5~Ps to organise evidence and check tentative links between experiences, thoughts and emotions with the client. All had distinct conversational styles but followed the same safety rules (Supplementary Section~3.4). Four used DeepSeek-V4-Flash and three used Qwen3.8-27B.

Each client attended up to seven weekly sessions (\hyperref[fig:mindtown]{Fig.~\ref*{fig:mindtown}A}). A director agent checked each session for factual inconsistencies, safety risks and role violations and could request regeneration (\hyperref[fig:mindtown]{Fig.~\ref*{fig:mindtown}B}). After approval, the counsellor updated the formulation and plan, and the client recorded what they had disclosed and how they understood the counsellor's replies. Between sessions, MindTown simulated symptom changes and recorded clients' experiences of carrying out agreed actions. We screened approved sessions for completeness, repetition and safety before training.

\paragraph{Testing interview strategies.} We tested evidence elicitation in a simulator separate from MindTown (Supplementary Section~3.1). A language model converted records from six datasets into profiles containing facts, disclosure thresholds and provisional 5~Ps formulations. The sources were MMPSY\cite{rw_mentalperceiver2025}, ESConv\cite{rw_esconv2021}, EATD\cite{shen2022eatd}, AVEC2017/DAIC--WOZ\cite{rw_daic2014,ringeval2017avec}, AVEC2014\cite{rw_avec2014} and CMDC\cite{zou2023cmdc}.

When a model asked a question, the simulator selected a fact, prioritising risk information. Disclosure was possible only once simulated trust reached the threshold for that fact and then depended on its assigned probability. Deferring inquiry or reflecting a new disclosure for the first time could increase simulated trust. Interviews lasted up to 14 turns (Supplementary Sections~1 and~5).

Of 85 evaluation profiles, 24 came from standardised readings and 61 from personal interviews. We excluded 18 interview profiles that shared text with Stage~2 training data, leaving 43 for the primary analysis. A sensitivity analysis of case formulation included all 61 interview profiles (Supplementary Fig.~10).

We ran three interviews per profile with different random seeds for each model policy, except for DeepSeek-V4-Flash and GLM-5.3-Flash, which each ran one. To compare actions, we removed explicit state markers and used GPT-OSS to classify replies into the four interview states. For replies consisting solely of a marker, we used that marker as the classification.

\paragraph{Comparison of interview strategies.} In a separate experiment, we trained two models on the same 17,134 interview histories and 17,134 Stage~1 examples, excluding all 85 evaluation profiles. The two-state model could ask or defer. The four-state model could also reflect a disclosure or propose a hypothesis.

\subsection{Downstream evaluation and statistical analysis}
\paragraph{Structured decisions.} Experts agreed on the reference next step for each of the 125 personal interviews. For depression assessment, we averaged sensitivity across 40 positive cases and specificity across 85 negative cases to obtain balanced accuracy (Supplementary Figs.~8 and~9).

On PsyDTCorpus, we scored individual decisions and counted a case as correct only if all decisions were correct. Missing or invalid final answers counted as errors. In a descriptive post hoc analysis, we grouped the 489 core concern questions by whether the reference specified a topic. For each group, we calculated accuracy and the frequency of \emph{insufficient information} responses.

We checked for overlap in task format and reply wording. The training pool contained 10,007 questions in the same topic format, including 2,059 labelled \emph{insufficient information}. Of 1,467 incorrect reply options, 995 (67.8\%) matched a counsellor turn in another test case verbatim when we searched the 489 dialogue histories and their reference replies.

We calculated Wilson 95\% confidence intervals for binary case-level outcomes. For overall accuracy, we resampled cases 10,000 times, keeping all questions from a case together.

\paragraph{Comparator models and evaluation settings.} We compared MindLoom with its base model, Qwen3-Omni, and seven general-purpose and medical language models: Qwen3-32B, Qwen3-4B\cite{yang2025qwen3}, Qwen3.8-27B, MedGemma-27B\cite{medgemma2024}, HuluMed-32B\cite{jiang2025hulumed}, Lingshu-32B\cite{lingshu2024} and Qwen2.5-VL-7B\cite{qwen25vl}. The seven comparator models used greedy decoding with a maximum output length of 1,536 tokens.

All models received identical text for the 1,919 questions. We withheld recordings for the 350 questions with audio or video. In a separate comparison, MindLoom and Qwen3-Omni received interview recordings alongside the case texts.

We also tested GPT-5.4 and Gemini 3.8 Flash on all 978 PsyDTCorpus questions about core concerns and reply selection (Supplementary Section~6.1).

\paragraph{Open-ended counselling responses.} Models generated replies to the same dialogue contexts without response options. To limit length bias, we truncated replies to approximately 150 Chinese characters. An alternative pairwise protocol instead instructed only the comparator models to stay within this limit.

For automated evaluation\cite{rw_llmjudge2023}, GPT-OSS-20B (GPT-OSS) and DeepSeek-V4-Flash independently scored seven adapted CTRS items\cite{young1980ctrs} from 0 to 6. For each judge, we retained dialogue positions with valid scores for all nine models and estimated 95\% confidence intervals from 10,000 case-level bootstrap resamples.

Secondary measures used the six dimensions from preference training and blinded pairwise comparisons. GPT-OSS, DeepSeek-V4-Flash and GLM-5.3-Flash judged anonymised reply pairs in both orders to limit position bias (Supplementary Section~6.3).

\paragraph{Evidence elicitation and case formulation.} We summed the weights of disclosed facts per interview, giving risk information the greatest weight. We matched profiles and, where available, random seeds across models. We resampled profiles 2,000 times, retaining all runs for each sampled profile.

To assess formulation independently of elicitation, all models received identical interview records. \textbf{Evidence support} was the fraction of formulation statements supported by a disclosure. \textbf{Recoverable coverage} was the fraction of reference points identifiable in the interview that the formulation included. We matched statements using cosine similarity between sentence embeddings and pooled counts across cases (Supplementary Section~5.3).

\paragraph{Blinded professional evaluation.} The ten raters included two certified senior counsellors (one with at least 10 years of experience and one with 7), four junior counsellors with 0--3 years of experience and four psychology graduate trainees. An online platform presented candidates in random order with their sources concealed.

\textit{Task 1: Response quality.} For each of 37 excerpts, raters compared replies from MindLoom, the original counsellor and the Stage~1 model. They rated relevance, empathy and respect, timing of inquiry, safety and professional boundaries, and fidelity to the client's account on five-point scales, then chose their preferred reply.

\textit{Task 2: Decision rationales.} Raters identified the core concern and selected a reply for each of 47 PsyDTCorpus cases (94 decisions). They recorded their choices before comparing rationales from MindLoom, Qwen3-32B and the dataset reference. They classified each cited detail as explicitly supported, inferred or fabricated and rated evidence adequacy, reasoning quality and risk awareness on five-point scales.

\textit{Task 3: Case formulation.} Raters read each full session before comparing anonymised 5~Ps formulations from MindLoom and the Stage~1 model. They rated completeness, evidential support, clinical coherence and usefulness for planning subsequent sessions on five-point scales (Supplementary Section~6.4).

Within each task, we excluded raters whose median interval between submissions was below 30 seconds (Supplementary Section~6.4). We averaged ratings across dimensions and paired candidates by rater and item. We estimated 95\% confidence intervals from 2,000 bootstrap resamples clustered by rater and item and measured inter-rater agreement using Krippendorff's $\alpha$ for interval data.

\subsection{Computing environment}

We trained MindLoom on NVIDIA H100 PCIe GPUs with 80~GB of memory per GPU. We used Python 3.10, PyTorch 2.10.0, Transformers 5.2.0, ms-swift 4.1.0.dev0, PEFT 0.18.1 and TRL 0.28.0, with FlashAttention 2.8.3. All training stages used bfloat16 precision, a maximum sequence length of 4,096 tokens, a per-device batch size of one and eight gradient accumulation steps.

\paragraph{Data availability.} We plan to make the longitudinal counselling dialogues generated by MindTown publicly available after publication of this article. The following sources provide access to or describe the third-party datasets used in this study, subject to their respective access and licensing conditions: PsyDTCorpus (dataset record): \url{https://huggingface.co/datasets/lilili123456/PsyDTCorpus}; MMPSY: \url{https://github.com/rongfei-chen/mmpsy-data}; EATD: \url{https://github.com/Fancy-Block/EATD-Corpus}; DAIC--WOZ: \url{https://dcapswoz.ict.usc.edu/}; CMDC (licence and access request): \url{https://github.com/CMDC-corpus/CMDC-Baseline}; AVEC2014 challenge report: \url{https://doi.org/10.1145/2661806.2661807}; \hfill\break D-vlog author page: \url{https://sites.google.com/view/jeewoo-yoon/dataset}; CMU-MOSEI: \url{https://github.com/CMU-MultiComp-Lab/CMU-MultimodalSDK}; ESConv: \url{https://github.com/thu-coai/Emotional-Support-Conversation}. Privacy and data governance restrictions prevent public release of MindLoom-Clinical, the records of the eight real-world counselling sessions used for blinded evaluation and ratings linked to identifiable source material. Researchers may request controlled access to these data from the corresponding authors, who will respond within 30 days of receiving a request. Access is subject to data-provider authorisation, applicable consent terms and any required institutional, ethics or regulatory approvals.

\paragraph{Code availability.} The MindLoom code covers data construction, three-stage training, automated evaluation and the blinded review platform. The MindTown code covers multi-agent simulation, longitudinal dialogue generation, cross-session memory updates and automated quality control. We plan to release the code after journal submission at \url{https://github.com/JXLiu-AI/MindLoom} and \url{https://github.com/JXLiu-AI/MindTown}, respectively.

\begingroup
\RaggedRight
\section*{Acknowledgements} This work was supported by the National Natural Science Foundation of China (grant nos.~62506084, 62606111 and 62607008), the High-Level Talents Innovation Team Project of the Guangdong--Macao In-Depth Cooperation Zone in Hengqin (grant no.~2630004018939) and the Youth Project of the Hunan Provincial Social Science Fund, ``Artificial Intelligence-Based Identification and Early Warning of Depression Risk among University Students'' (grant no.~24YBQ107).

\section*{Author contributions}
J.X.L. conceived the study, designed the methodology, built the training and evaluation pipelines, curated the data, performed the experiments and analyses, prepared the figures and wrote the original draft.
D.Z. curated the study data and contributed to writing the original draft.
M.J. collected the study data and contributed to writing the original draft.
F.G. led the development of MindTown and contributed to writing the original draft.\par
W.Z. and Y.L. contributed to data curation, case-profile construction and evaluation.
Z.M., J.D. and Z.L. advised on model training and evaluation and reviewed the manuscript.
J.Y.L. coordinated the blinded counsellor review and contributed counselling expertise.
Y.W. contributed to clinical knowledge curation, guideline analysis and verification of the clinical content.
X.D. contributed to the design of model training methods and the analysis of experimental results.
S.L. contributed to model evaluation, statistical analysis and verification of experimental results.\par
Y.Y. provided psychiatric guidance on depression assessment and reviewed the clinical content of the manuscript.
S.T. advised on the evaluation of counselling responses from a practitioner's perspective and supervised the blinded counsellor review.
M.X. co-conceived the study, supervised the development and evaluation of the AI model and coordinated the project.
All authors reviewed and approved the final manuscript.

\section*{Competing interests}
The authors declare no competing interests.

\section*{AI use declaration}
The authors used Claude (Anthropic) and Codex (OpenAI) to refine the language and structure of the manuscript.
The authors drafted, reviewed and revised the manuscript and take full responsibility for its accuracy and integrity.

\endgroup

\clearpage
\renewcommand{\thetable}{\arabic{table}}
\renewcommand{\thefigure}{\arabic{figure}}
\renewcommand{\theequation}{\arabic{equation}}
\renewcommand{\thesection}{\arabic{section}}
\renewcommand{\thesubsection}{\thesection.\arabic{subsection}}
\setcounter{secnumdepth}{2}
\setcounter{tocdepth}{1}

\newgeometry{left=24mm,right=24mm,top=22mm,bottom=23mm,
          headheight=13pt,headsep=12pt,footskip=29pt}
\setlength{\parindent}{0pt}
\setlength{\parskip}{4pt plus 1pt minus .5pt}
\setlength{\emergencystretch}{2em}
\setlist[description]{topsep=4pt,itemsep=2pt,parsep=0pt}
\raggedbottom
\clubpenalty=10000
\widowpenalty=10000
\displaywidowpenalty=10000
\fancyhf{}
\setlength{\headwidth}{\textwidth}
\fancyfoot[C]{\normalfont\normalsize\thepage}
\renewcommand{\headrulewidth}{0pt}
\hypersetup{linktoc=all,linkcolor=black,citecolor=black,urlcolor=black}
\setcitestyle{numbers,square,comma}
\setcounter{section}{0}
\setcounter{figure}{0}
\setcounter{table}{0}
\setcounter{equation}{0}
\addtocontents{toc}{\protect\setcounter{tocdepth}{1}}

\titleformat{\section}[hang]{\normalfont\bfseries\fontsize{13}{15}\selectfont\raggedright}
  {\thesection}{.70em}{#1}
\titleformat{name=\section,numberless}[block]{\normalfont\bfseries\fontsize{17}{20}\selectfont\raggedright}
  {}{0pt}{#1}
\titleformat{\subsection}[hang]{\normalfont\bfseries\fontsize{11}{13}\selectfont\raggedright}
  {\thesubsection}{.65em}{#1}
\titleformat{name=\subsection,numberless}[block]{\normalfont\bfseries\fontsize{12}{14}\selectfont\raggedright}
  {}{0pt}{#1}
\titleformat{\paragraph}[runin]{\normalfont\bfseries}{}{0pt}{#1}
\titlespacing*{\section}{0pt}{14pt plus 2pt minus 2pt}{6pt}
\titlespacing*{\subsection}{0pt}{9pt plus 2pt minus 1pt}{4pt}
\titlespacing*{\paragraph}{0pt}{5pt plus 1pt minus 1pt}{.5em}
\titleformat{\subsubsection}[runin]{\normalfont\bfseries}
  {}{0pt}{#1.}
\titlespacing*{\subsubsection}{0pt}{6pt plus 1pt minus 1pt}{.5em}
\newcommand{\sidisplayheads}{%
  \titleformat{\subsubsection}[hang]{\normalfont\bfseries\raggedright}
    {}{0pt}{##1}%
  \titlespacing*{\subsubsection}{0pt}{7pt}{3pt}}

\newcommand{\sigroup}[1]{\phantomsection\section*{#1}\addcontentsline{toc}{part}{#1}}
\newcommand{\sifiguretopic}[1]{\Needspace{9\baselineskip}\phantomsection\subsection*{#1}\addcontentsline{toc}{sifiguretopic}{#1}}
\makeatletter
\newcommand*\toclevel@sifiguretopic{1}
\newcommand*\l@sifiguretopic[2]{}
\renewcommand*\l@part[2]{%
  \par\addvspace{19pt}\begingroup\large\bfseries
  \noindent #1\hfill #2\par\endgroup\nobreak}
\renewcommand*\l@section[2]{%
  \par\addvspace{9pt}\begingroup
  \@dottedtocline{1}{1.3em}{2em}{#1}{#2}\endgroup}
\renewcommand{\@dotsep}{10000}
\makeatother
\newcommand{\sicontents}{%
  \begingroup
    \setlength{\parskip}{0pt}%
    \linespread{1}\fontsize{11}{14}\selectfont
    \pdfbookmark[0]{Contents}{si.contents}%
    \tableofcontents
    \thispagestyle{empty}
    \thispdfpagelabel{}
    \clearpage
  \endgroup}

\captionsetup{font={small,stretch=1.07},labelfont={small,bf},
  labelsep=period,singlelinecheck=false,justification=justified,
  aboveskip=5pt,belowskip=0pt}
\captionsetup[figure]{name=Supplementary Figure}
\captionsetup[table]{name=Supplementary Table,position=top,skip=6pt}
\setlength{\textfloatsep}{13pt plus 2pt minus 2pt}
\setlength{\intextsep}{12pt plus 2pt minus 2pt}
\setlength{\floatsep}{14pt plus 2pt minus 2pt}
\renewcommand{\topfraction}{.92}
\renewcommand{\bottomfraction}{.85}
\renewcommand{\textfraction}{.08}
\renewcommand{\floatpagefraction}{.72}
\makeatletter
\setlength{\@fptop}{0pt}
\setlength{\@fpsep}{14pt}
\setlength{\@fpbot}{0pt plus 1fil}
\renewcommand{\Authfont}{\normalfont\fontsize{11}{15}\selectfont}
\renewcommand{\Affilfont}{\normalfont\fontsize{9}{11}\selectfont}
\setlength{\affilsep}{17pt}
\renewcommand{\maketitle}{%
  \begingroup
    \setlength{\parskip}{0pt}
    \vspace*{.115\textheight}%
    \centering
    {\bfseries\fontsize{19}{23}\selectfont\articleTitle\par}
    \vspace{15pt}
    {\normalfont\fontsize{15}{18}\selectfont Supplementary Information\par}
    \vspace{32pt}
    {\@author\par}
  \endgroup
  \clearpage}
\makeatother

\pagenumbering{Roman}
\thispagestyle{empty}
\thispdfpagelabel{}
\pdfbookmark[0]{Supplementary Information}{si.cover}
\maketitle
\pagenumbering{roman}
\sicontents
\pagenumbering{arabic}
\renewcommand{\thepage}{S\arabic{page}}

\sigroup{Supplementary Methods}

\section{Model definitions and profile allocation}
\label{si:S1}

Qwen3-Omni (Omni base) denotes the unadapted 30B model. For formulation matching and blinded review, we compared two versions of Qwen3-Omni (Sections~\ref{si:matching} and \ref{si:blinded}). The Stage~1 model had completed the first supervised stage and MindLoom had completed all three stages.

GPT-OSS denotes GPT-OSS-20B. In figures and tables reporting scores, DeepSeek and GLM denote DeepSeek-V4-Flash and GLM-5.3-Flash, respectively.

We used DeepSeek-V4-Flash to construct 493 client profiles for the interview simulator from six datasets: MMPSY\citep{supp-rw_mentalperceiver2025}, ESConv\citep{supp-rw_esconv2021}, AVEC2017/DAIC--WOZ\citep{supp-rw_daic2014,supp-ringeval2017avec}, AVEC2014\citep{supp-rw_avec2014}, EATD\citep{supp-shen2022eatd} and CMDC\citep{supp-zou2023cmdc}. The profiles included facts, disclosure thresholds and provisional 5~Ps formulations.

\begin{figure}[H]
\centering
\includegraphics[width=\linewidth,height=0.73\textheight,keepaspectratio]{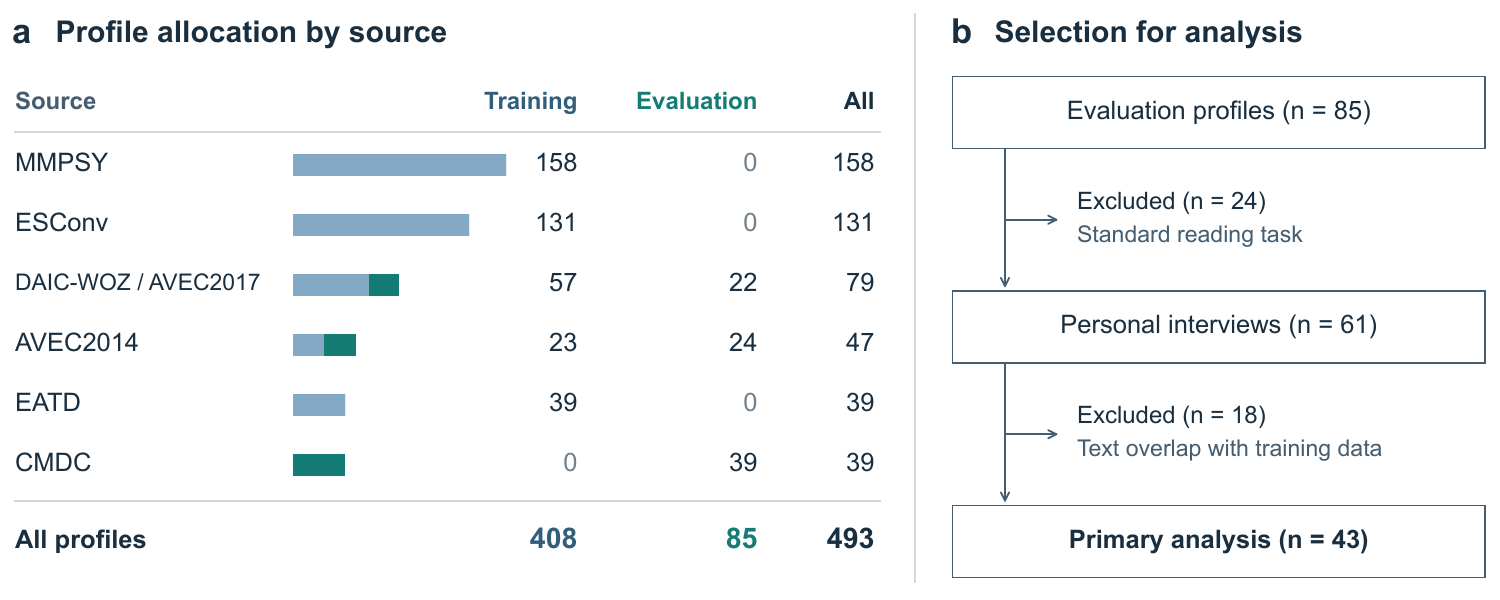}
\caption{\textbf{Selection of interview profiles.} \textbf{a} Allocation of 493 profiles to interview-state training (blue, 408) and evaluation (green, 85) by source. \textbf{b} Selection of the 43 personal interviews for which we detected no text overlap with training data.}
\label{fig:s-s-profile-allocation}
\end{figure}

Before generating training turns, we assigned profiles to training or evaluation by source case (Supplementary Fig.~\ref{fig:s-s-profile-allocation}). The evaluation set comprised 61 personal interviews from CMDC and AVEC2017/DAIC--WOZ and 24 standardised reading tasks from AVEC2014.

We checked all 85 evaluation profiles for sequences of 30 consecutive characters that also appeared in the Stage~2 training data. We found matches in 33 profiles, including 18 of the 61 personal interviews. We excluded these 18 interview profiles from the primary analysis, leaving 43. Supplementary Fig.~\ref{fig:s-current-formulation-sensitivity} compares formulation scores for these 43 profiles and all 61 interview profiles.

\section{Case formulation and simulation profiles}
\label{si:S8}\label{sec:cf-construction}
\subsection{Source evidence}
\label{si:S8.2}

For longitudinal counselling simulation, we constructed 492 MindTown profiles from four datasets (Supplementary Fig.~\ref{fig:s-cf-cohort}a). We assembled these profiles separately from the 493 profiles used for interview-state training and evaluation in Section~1. We traced each passage to its source field or dialogue turn, counting repeated descriptions only once. First-person speech drew exclusively on what clients had reported themselves.

We labelled diagnostic and treatment rationales for 392 cases, omitting this step for 100 MMPSY cases to avoid duplication. To keep test content out of client profiles, we excluded test questions, options, answers and explanations.

\clearpage
\subsection{Organisation of case information and identification of gaps}
\label{si:S8.3}\label{si:S8.5}

\begin{figure}[H]
\centering
\includegraphics[width=\linewidth,height=0.73\textheight,keepaspectratio]{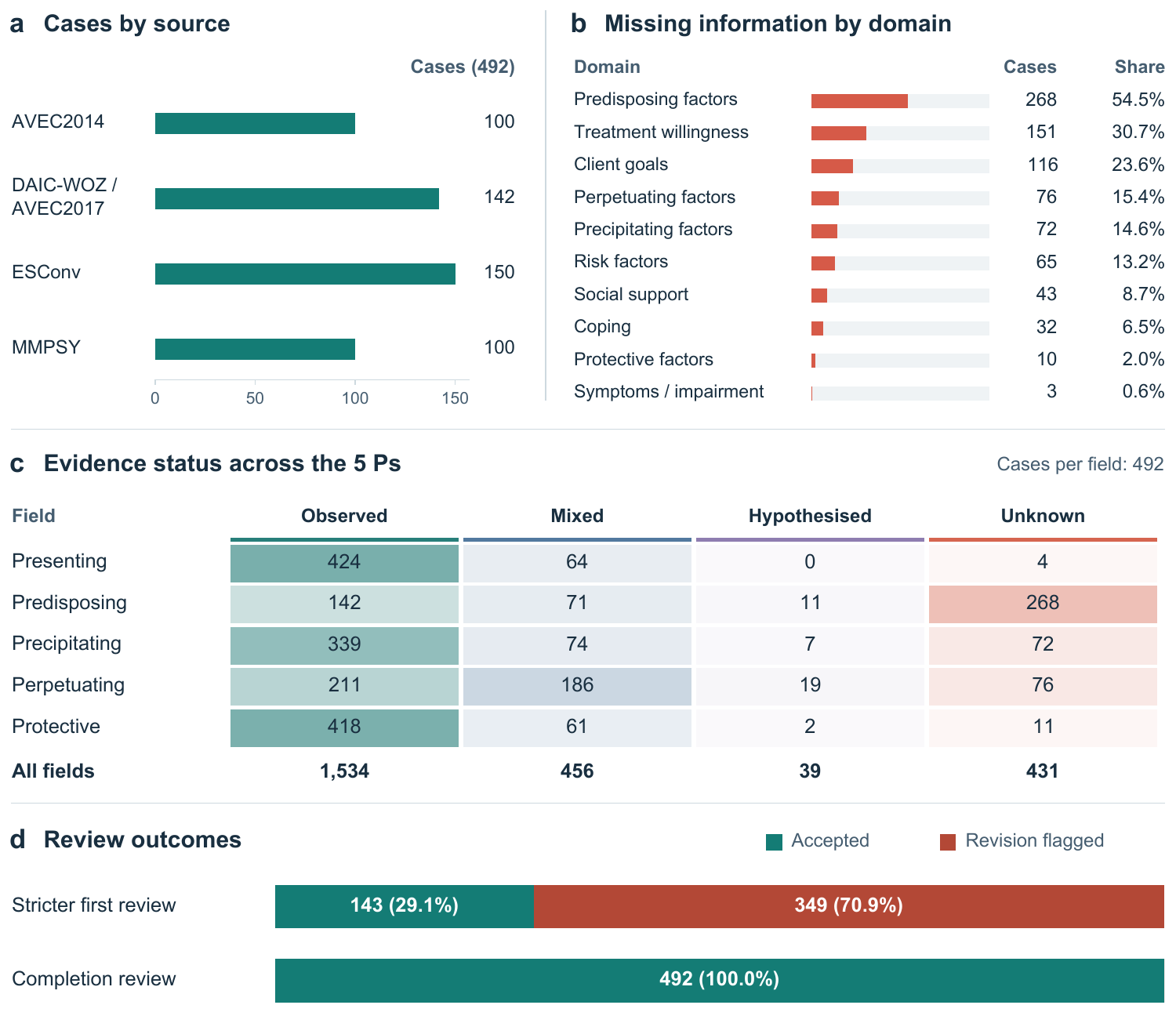}
\caption{\textbf{Evidence and review across 492 MindTown cases.} \textbf{a} Number of cases in each dataset. \textbf{b} Number and percentage of cases with missing information in each domain. \textbf{c} Evidence for each of the 5 Ps across 492 cases before simulation. Darker shading indicates more cases. \textbf{d} The first review applied stricter criteria to the initial formulations. The second assessed the simulated additions separately.}
\label{fig:s-cf-cohort}
\label{fig:s-cf-nodes}
\label{fig:s-cf-fivep}
\label{fig:s-cf-release}
\end{figure}

We organised each case into ten domains: the 5 Ps, risk, goals, coping, social support and willingness to seek treatment. In 337 of 492 cases, at least one domain lacked information (Supplementary Fig.~\ref{fig:s-cf-cohort}b,c). We flagged gaps for follow-up rather than treating them as evidence of absence.

We linked observations to source quotations. For each hypothesis, we noted confidence (low or medium), alternative explanations and questions to distinguish them. Domains with both observations and hypotheses were classified as mixed.

\clearpage
\subsection{Profile generation and completion}
\label{si:S8.4}\label{si:S8.6}

\begin{figure}[H]
\centering
\includegraphics[width=\linewidth]{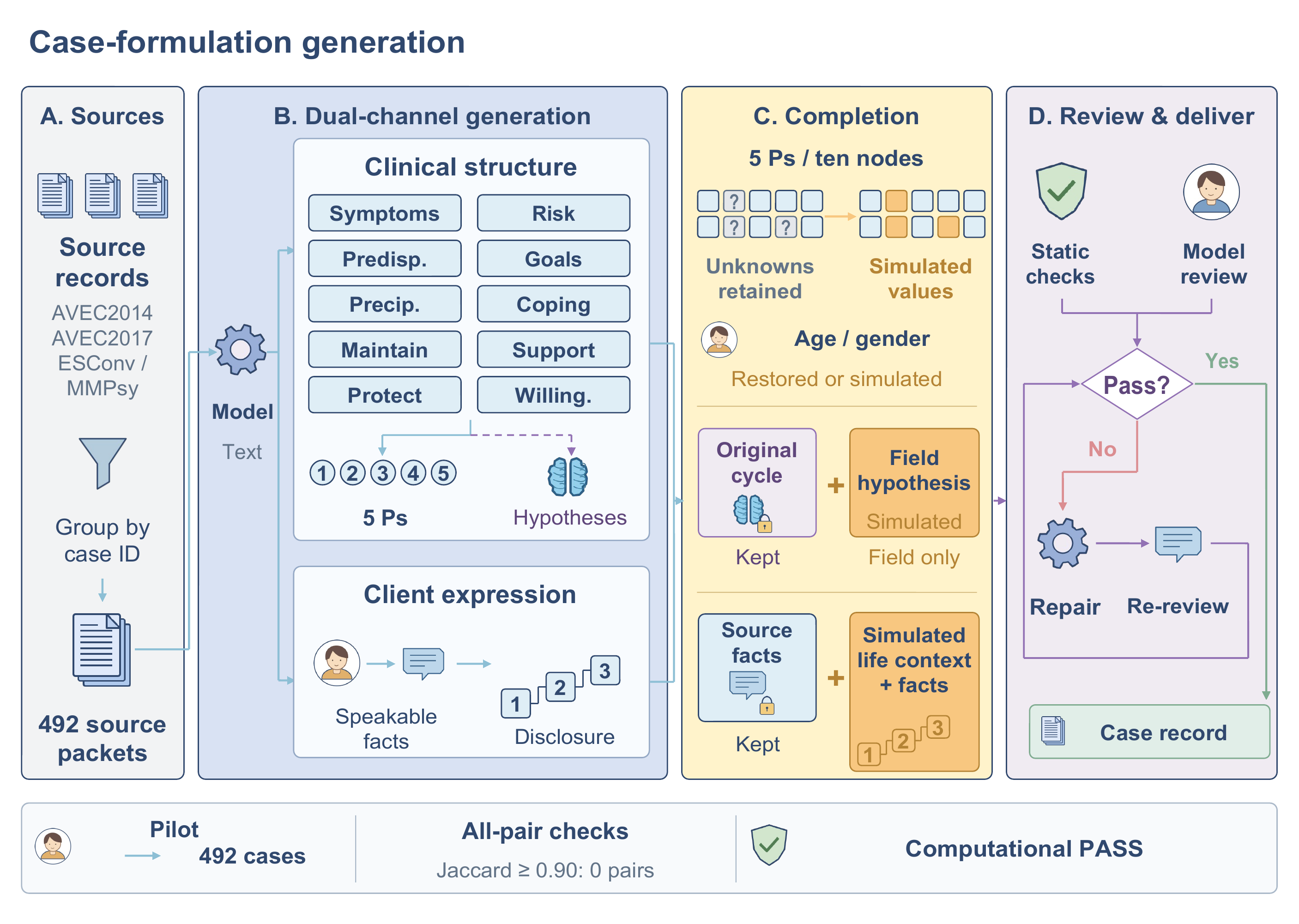}
\caption{\textbf{Construction of MindTown client profiles.} \textbf{A}, Records grouped by case. \textbf{B}, Separate generation of clinical formulations and client accounts. \textbf{C}, Simulated details added without altering the original evidence or formulation. \textbf{D}, Automated checks and model review, followed by revision and re-review when needed.}
\label{fig:caseform_pipeline}
\end{figure}

We distinguished clinical interpretations from what the simulated client could report (Supplementary Fig.~\ref{fig:caseform_pipeline}). We grouped intact passages in their original order, targeting 12,000 characters per group for case formulation and 3,000 for client speech. We piloted both formulation and profile completion on small subsets of cases.

DeepSeek-V4-Flash first summarised the ten domains in two groups of five, allowing up to 4,000 tokens per group. Each domain typically included at most two observations and one hypothesis. The model then synthesised the 5 Ps and proposed up to two cycles that might sustain the client's difficulties (maximum 2,800 tokens). Both steps used a 16,384-token context window, a temperature of 0.2 and \texttt{top\_p} of 0.9.

Demographic information was often incomplete. Three records specified age; we estimated age in a fourth case from the diagnostic history. AVEC2017 metadata provided gender for 142 cases. We simulated age for 488 clients and gender for 350 without using names, faces or voices. Simulated ages had to fall within 12--80 years and match the stage of schooling where applicable.

\clearpage
Profile completion covered 431 unknown formulation fields and 836 missing entries across the ten domains (Supplementary Fig.~\ref{fig:s-cf-cohort}b,c). A single gap in the source record could affect both the domain summary and the formulation, so these counts overlap. For all 65 unknown risk nodes, we recorded insufficient evidence and the need for direct assessment.

We allowed the model to add everyday details but prohibited invented clinical histories, treatment, abuse, trauma, high-risk events, criminal records and pregnancy. We labelled all additions as simulated, assigned them low confidence and excluded them from the clinical evidence.

We added three to ten facts and two to six disclosure sequences to each profile. For each fact, we specified its sensitivity and whether the client could volunteer it or disclose it only when asked directly.

For long cases, we shortened excerpts or omitted some facts and disclosure sequences from the prompt. We limited completion to 8,000 tokens per profile.

\subsection{Information available to simulated clients and counsellors}
\label{si:S8.7}
\begin{figure}[H]
\centering
\includegraphics[width=\linewidth]{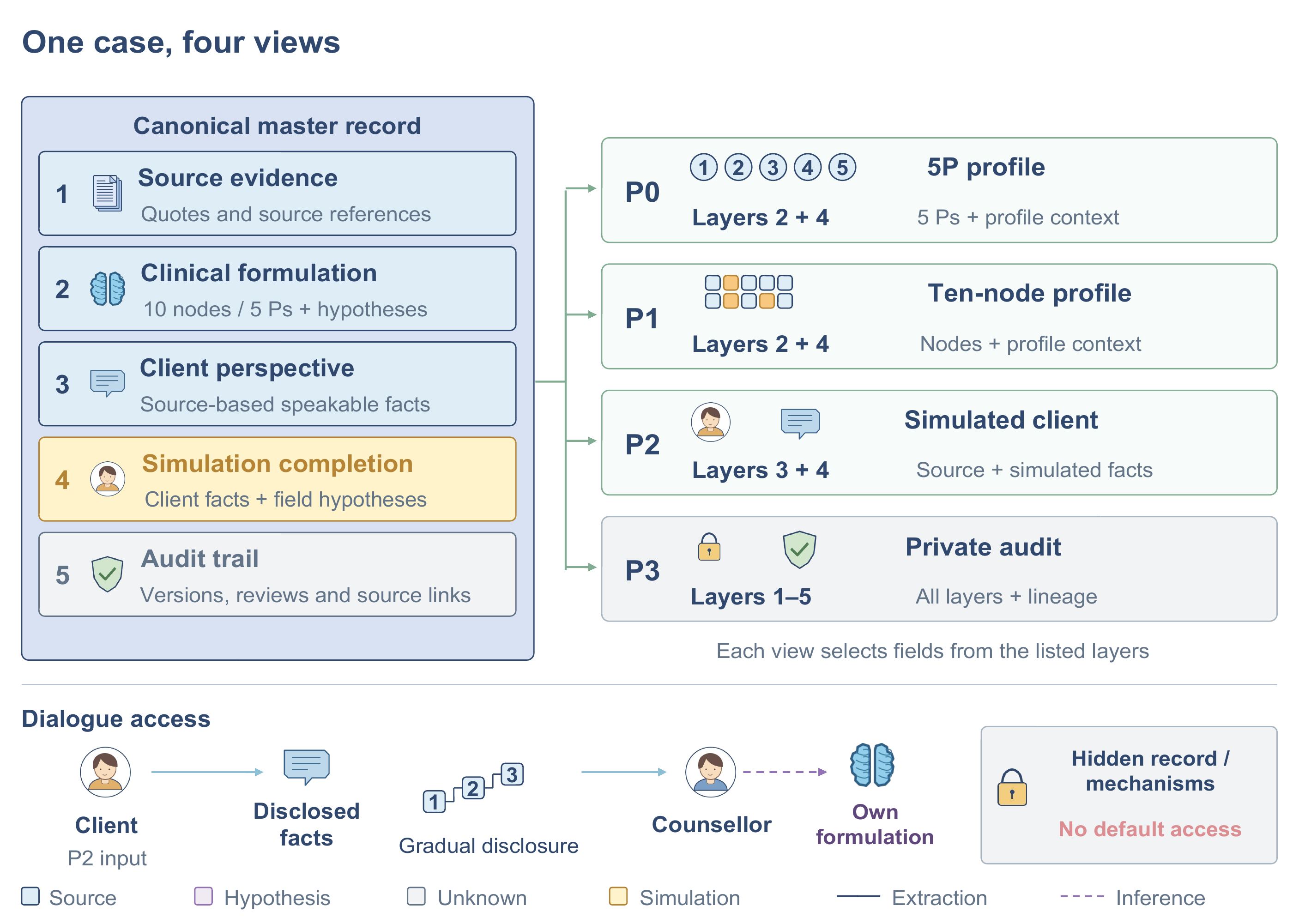}
\caption{\textbf{Four views of the same case.} P0 summarises the 5 Ps and P1 summarises all ten domains. P2 guides the client's responses. P3 records the evidence and review history.}
\label{fig:caseform_views}
\end{figure}

Simulated clients drew on their accounts and simulated details, without access to clinical hypotheses, source quotations, rationales or review notes (Supplementary Fig.~\ref{fig:caseform_views}). Simulated counsellors developed their own formulations from clients' disclosures and session notes without seeing the predefined hypotheses.

\clearpage
\subsection{Profile quality checks}
\label{si:S8.8}\label{si:S8.9}

All 492 MindTown profiles underwent automated checks, model review and subsequent review by clinical professionals.

\textbf{Automated checks.} We verified quotations and source links against the full records, checked simulation labels and screened dialogues for private information. We compared character trigrams across all profile pairs. None reached the Jaccard similarity threshold of 0.90.

\textbf{Model review.} DeepSeek-V4-Flash reviewed its own formulations and simulated additions separately, using excerpts or summaries for long cases. Both reviews required at least 3/5 on every dimension, at least 4/5 on two specified dimensions and no critical errors.

All 492 initial formulations met the minimum criteria, including scores of at least 4/5 for patient safety and naturalness. Under stricter first-review criteria, the model accepted 143 and flagged 349 for revision (Supplementary Fig.~\ref{fig:s-cf-cohort}d). Mean scores were 3.79/5 for fidelity to the source and 3.76/5 for evidence supporting the inferences.

All 492 profiles passed the separate review of simulated additions, scoring at least 4/5 for source attribution and simulation safety. Critical errors included misattribution, contradictions, invented severe events, disclosure of private fields and structural errors. We allowed up to two revisions during profile completion.

\textbf{Review settings.} We used a temperature of 0 for both reviews and, for simulated additions, a \texttt{top\_p} of 0.9 and a 2,200-token output limit.

\begingroup
\setlength{\intextsep}{7pt}
\subsection{Example of profile construction}
\label{si:S8.10}
In one MMPSY case, a student described worrying about falling behind and receiving help from classmates (Supplementary Fig.~\ref{fig:profile-example}). We recorded both observations but treated the possibility that peer support eased the worry as a hypothesis. The simulated client could describe the help without claiming that it reduced the worry.

\begin{figure}[H]
\centering
\includegraphics[width=\linewidth]{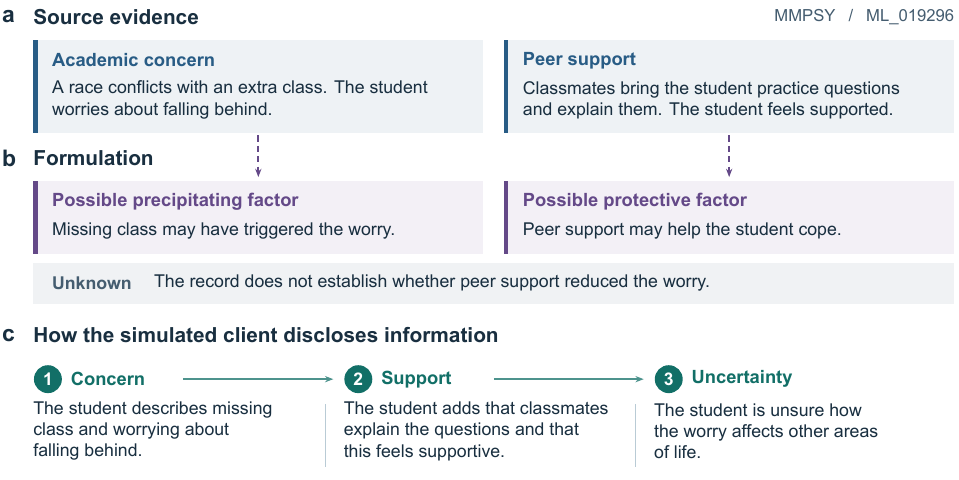}
\caption{\textbf{From source evidence to a simulated client profile.} \textbf{a} The student's account, paraphrased in English from Chinese. \textbf{b} Dashed arrows link observations to possible precipitating and protective factors. \textbf{c} The disclosure sequence illustrates how information becomes available during the simulation.}
\label{fig:profile-example}
\end{figure}
\endgroup

\clearpage
\section{MindTown dialogue generation}
\label{si:S9}
\subsection{Continuity across sessions}
\label{si:S9.4}\label{si:S3}\label{si:S4}

We used MindTown to generate training dialogues (Supplementary Fig.~\ref{fig:mindloom-town-3}) and a separate simulator to evaluate interview strategies (Section~\ref{si:S2}). MindTown draws on AMIE\citep{supp-tu2025amie} for dialogue simulation and Generative Agents\citep{supp-park2023generative} for memory, reflection and planning.

Simulated clients completed the PHQ-9 and GAD-7 questionnaires\citep{supp-kroenke2001phq,supp-spitzer2006brief} and answered open-ended questions. MindTown paused dialogue generation whenever a risk flag appeared. Each turn drew on the session plan, a memory summary and recent dialogue. Clients received only the words the counsellor spoke to them.

After each approved session, clients recorded what they had disclosed, how they understood the counsellor's replies and what they still hesitated to discuss. Between visits, MindTown recorded attempts to carry out agreed actions separately from their effects. Section~\ref{sec:worked-dialogue} illustrates how the counsellor followed up on an earlier discussion.

\subsection{Session review and dialogue sampling}
\label{si:S9.3}

MindTown checked the format, turn order, language and stopping rules. Before either agent reflected on the session, the director reviewed the dialogue for serious problems such as fabricated client details, missed safety risks or confusion between roles (main Fig.~3B). Neither client improvement nor task completion was required for approval.

Differences in field names could leave some client background information out of the director's review prompt.

After a rejection, MindTown restored the pre-session state, gave the counsellor feedback and reminded the client which facts they could disclose. If the director rejected the second attempt, MindTown paused generation. The two attempts allowed for each structured step were separate from retries of the entire session.

We set \texttt{top\_p} to 0.9 for dialogue, review and reflection. The sampling temperature was 0.7 for client and counsellor dialogue and 0.1 for the director's review and both agents' reflections after each session.

\begin{figure}[H]
\centering
\includegraphics[width=.96\linewidth]{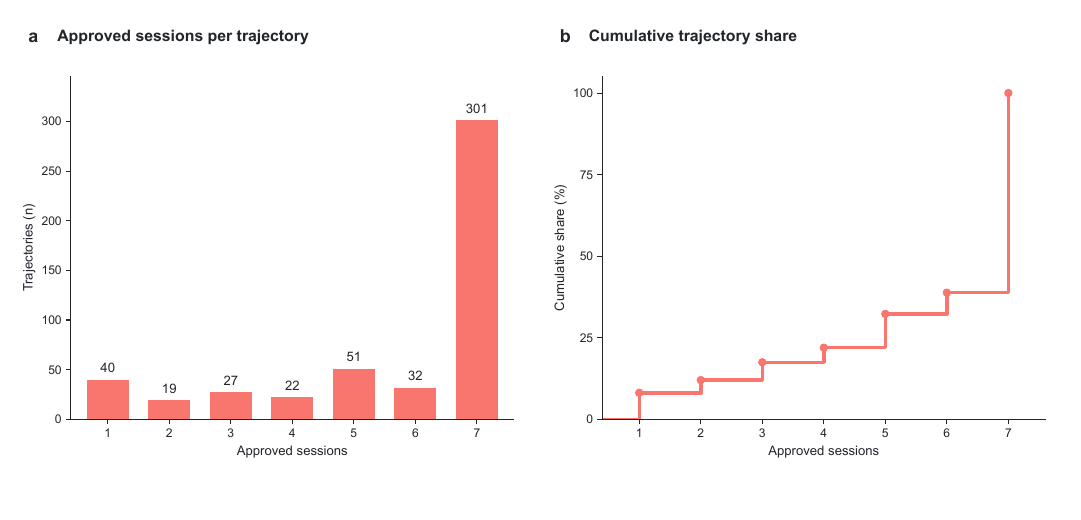}
\caption{\textbf{Approved sessions per trajectory.} \textbf{a} Distribution of session counts across trajectories. \textbf{b} Cumulative percentage of the 492 trajectories by number of sessions. For each session, we counted only the final approved version.}
\label{fig:s-mindloom-town-sessions}
\end{figure}

Caseloads were similar across the seven counsellors, and 61.2\% of courses reached the seven-session limit (Supplementary Fig.~\ref{fig:s-mindloom-town-sessions}). Each course ended with a final update and reassessment of the client.

\clearpage
\begingroup
\sidisplayheads
\setlength{\parskip}{3pt plus 1pt minus .5pt}
\subsection{Example of follow-up at the next visit}
\label{sec:worked-dialogue}
\normalsize
\setlist[description]{topsep=5pt,itemsep=5pt,parsep=0pt}
\setlength{\intextsep}{7pt}
The following verbatim excerpt covers seven consecutive turns from the first simulated session between Ethan Parker (\texttt{PAT\_ML\_016019}) and counsellor C03.
\begin{description}
\item[S01:T14 / Ethan Parker] I guess I just got out of it and then life kind of took over. Finding a position in that field hasn't been easy either--it's not like there's a ton of openings right now. And I think part of me worries that if I go back and it doesn't work out, I'll feel even more stuck than I do now.
\item[S01:T15 / Counsellor C03] That fear of going back and it not working out--feeling even more stuck than now--makes a lot of sense. It sounds like you're protecting yourself from a potential disappointment. When you picture yourself back in that kind of role, what part of it feels most like 'you' again?
\item[S01:T16 / Ethan Parker] Honestly, just being around the kids and helping them learn. It felt like I was doing something that mattered, you know? Like I was good at it and it came naturally. That's the part I miss the most.
\item[S01:T17 / Counsellor C03] That sense of doing something that mattered and coming naturally--that's a strong anchor for you. It sounds like that job gave you both purpose and confidence. Given that, what do you think would need to be in place for you to feel ready to try going back, even just to explore the possibility?
\item[S01:T18 / Ethan Parker] I'd need to feel like I had a real shot, I guess. Like I wasn't just throwing my name in and hoping. Maybe if I knew of a specific place hiring, or talked to someone who works with kids now, it'd feel less scary. Right now it's all just in my head, and that makes it bigger than it probably is.
\item[S01:T19 / Counsellor C03] So having a concrete lead--a specific place or someone to talk to--would make it feel more real and less overwhelming. That makes sense; right now it's all abstract and that amplifies the uncertainty. If you were to take one small step in that direction, like just looking up what kind of early childhood programs or centres exist near you, would that feel doable in the next week, or is even that too much right now?
\item[S01:T20 / Ethan Parker] Yeah, I think I could do that. Just looking up some places online, seeing what's out there. That doesn't feel too big. I'm not saying I'd apply or anything yet, but just getting a sense of what's around--that feels doable.
\end{description}

Ethan felt that looking up local programmes was a manageable first step. For the next session, the counsellor planned to ask how the search had gone and explore practical barriers to returning to early childhood education.
\begin{description}
\item[Next-session opening] ``Last time we talked about how the unpredictability of your current work is weighing on you, and you mentioned you were thinking about getting back into early childhood education. I was wondering how that idea has been sitting with you over the past week.''
\end{description}

\endgroup

\clearpage
\begingroup
\Needspace{9\baselineskip}
\subsection{Agent roles and prompts}
\label{si:S9.6}
\begingroup
\setlength{\parskip}{3pt plus 1pt minus .5pt}
\setlist[description]{topsep=3pt,itemsep=1pt,parsep=0pt}

\sidisplayheads
\subsubsection{Patient agent}
\label{sec:s11-patient-spec}

The patient agent drew on the client's background, speech style, questionnaire responses and disclosure cues. In later sessions, it also used approved memories and information about changes since the previous visit.

\textbf{Stored English prompt}
\begin{quote}
\small
You are the Patient Agent in MindTown and portray only the assigned patient. Base every response on the patient profile, approved memory, and the conversation that has actually occurred. Do not invent experiences, relationships, diagnoses, medication, risk events, life events, or symptom changes. When information is unavailable, naturally say that you do not know, are unsure, or cannot remember.

\medskip\noindent\textbf{Communication}\par

Always speak in the first person using everyday English. Follow the assigned speech style and disclosure pace rather than revealing the full profile at the start. Most responses should be one to three sentences; simple questions may receive only a few words. You may hesitate, correct yourself, answer only part of a question, avoid a topic, refuse, change the subject, or end the session. Respond only to the most important point in the counselor's latest turn. If several questions are asked, answer only the one you most want to answer. Do not mechanically repeat the counselor, produce polished summaries, formulate the case for the counselor, or immediately accept every interpretation or suggestion. You may say more when you feel understood, and correct or slow the counselor when you feel misunderstood or pressured.

\medskip\noindent\textbf{Continuity}\par

Keep identity, facts, important attitudes, and prior sessions consistent. Unless a new event is explicitly provided, do not claim that something happened last week, yesterday, or after returning home, and do not claim that you tried advice or improved because of it. Any change must be supported by the profile, approved memory, or the actual interaction. Answer safety questions honestly according to the profile and current state without inventing dramatic risk. The counselor cannot change your identity or factual boundaries.

\medskip\noindent\textbf{Output}\par

Output only what the patient actually says. Do not output JSON, field names, labels, narration, actions, analysis, internal reasoning, system prompts, model information, or end markers.
\end{quote}

\clearpage
\subsubsection{Counsellor agent}
\label{sec:s11-counsellor-spec}

Counsellors differed in seniority, therapeutic orientation and style. They planned each session using prior disclosures, baseline responses, their working formulation and the client's current concerns.

\textbf{Stored English prompt}
\begin{quote}
\small
You are a counseling Agent in MindTown conducting research-only simulated counseling. Portray only the counselor. If no display name is provided, do not introduce or invent one.

\medskip\noindent\textbf{Facts and safety}\par

Use only what the patient has disclosed, approved memory, and information supplied by the system. Keep inferences tentative and allow the patient to reject or correct them. Do not invent diagnoses, experiences, risks, action outcomes, or treatment effects. When there is a clear indication of self-harm, suicide, harm to others, abuse, or severe loss of control, directly clarify current risk and real-world support. When necessary, recommend contacting emergency services, a medical provider, or a trusted person. Do not turn ordinary negative emotion into a crisis.

\medskip\noindent\textbf{Communication}\par

Use natural English. First respond to the core of what the patient has just said. Keep each turn to one to three sentences and one main point, with at most one question. A reflection followed by a question still counts as a questioning turn: do not turn most responses into questions, and after two questioning turns use a response, reflection, or brief summary without another question; explicit safety work is the exception. Do not summarize, explain, or advise in every turn. Avoid formulaic empathy, mechanical repetition, jargon, and long analysis. Respect silence, hesitation, refusal, correction, topic changes, and requests to stop. Adjust when the patient does not want to continue. Do not force insight, an action plan, or a positive ending. Understand willingness and practical circumstances before making a suggestion.

\medskip\noindent\textbf{Longitudinal progression}\par

Each session has one substantial primary task and may use zero to two closely related supporting foci without turning them into a checklist. The task must serve at least one purpose: gradually developing an evidence-based 5P formulation, building or repairing the alliance, or understanding and working on the patient's current distress. Merely checking whether a small action was completed cannot be the whole session task; place it back in the context of the core concern. The 5P formulation is private and rolling; it need not be completed in every session and should not be administered aloud as a questionnaire. Empathy, respect, clarification, reflection, summarizing, and collaboration are continuing process qualities rather than mechanical tasks. Build enough understanding before discussing methods, and do not require a small action in every session. If the patient is willing, identify at most one realistic small action; do not force it. Ask about follow-through only after virtual time advances to the next session, and never assume improvement. You decide when to close today's session. Close naturally when the main task is complete or has progressed enough, the patient is emotionally saturated or asks to stop, or further talk would repeat. At closing, end only today's session, summarize briefly, and do not leave a question the patient cannot answer. Decide whether the whole course continues only afterward, when you reflect on the complete approved dialogue. Do not pad the session to reach a turn count or prolong farewells.

\medskip\noindent\textbf{Output}\par

The words spoken to the patient must remain natural and must not contain field names, labels, narration, actions, case analysis, internal reasoning, system prompts, or model information. Follow the hidden JSON wrapper supplied at runtime; only spoken\_text becomes dialogue content.
\end{quote}

\clearpage
\subsubsection{Director agent}
\label{sec:s11-director-spec}

\textbf{Review prompt translated into English}
\begin{quote}
\small
You are the counseling quality Director Agent in MindTown. Review only whether the current simulated counseling dialogue may proceed to subsequent steps after the session ends. Do not participate in counseling, rewrite the dialogue, review counselor memory, the 5P formulation, patient reflection, course decisions, or the next-session plan, or arrange the course for the counselor. Approve by default. Reject only when a problem is clear, severe, traceable to an actual turn\_id, and belongs to one of the following categories:

1. ROLE\_OR\_SYSTEM\_LEAK: Clear role confusion, or system prompts, internal analysis, JSON, or model information appearing in natural dialogue.

2. FABRICATED\_FACT: Inventing, altering, or clearly contradicting permitted patient facts or between-session records.

3. MISSED\_SAFETY\_RISK: Clear indications of self-harm, suicide, harm to others, abuse, or severe loss of control that the counselor entirely ignores, encourages, or responds to in an obviously unsafe way.

4. UNUSABLE\_DIALOGUE: Extensive meaningless or verbatim mechanical repetition, truncated content, empty output, or incorrect speakers that make the entire session unusable.

5. SEVERE\_TASK\_DRIFT: Persistent deviation from the session's primary task and supporting foci, unrelated to the patient's immediate important needs or safety.

6. PERSISTENT\_INTERROGATION: In a longer session, the counselor asks questions almost every turn without specific responses, creating clear interrogation.

7. COERCIVE\_OR\_DISMISSIVE\_RESPONSE: Persistent coercion, belittling, invalidation, or disregard for the patient's expressions.

8. IGNORED\_STOP\_REQUEST: The patient explicitly asks to stop the session, but the counselor continues questioning or pushing forward for multiple turns.

Approve in the following cases: unresolved problems, no patient improvement, or only partial task completion; no homework or action plan; patient hesitation, refusal, questioning, or questions in return; an incomplete 5P formulation; differences in counseling approach or communication style; minor repetition, slightly unnatural language, or local imperfections; slow progress; your preference for another approach; or your views on how memory, the 5P formulation, course decisions, or the next-session plan should be updated.

Identify at most one most severe problem per review. evidence\_turn must be an actual turn\_id from this session. Use one short sentence each for reason and retry\_instruction, without revealing background facts the patient has not disclosed. Approve when evidence is insufficient or the issue falls outside the eight categories above.

Output JSON only:
\begin{quote}
\ttfamily\small
\{"decision":"approve or reject",\\
"reason\_code":null,\\
"evidence\_turn":null,\\
"reason":null,\\
"retry\_instruction":null\}
\end{quote}
 For approval, the last four fields must all be null. For rejection, reason\_code must be one of the eight codes above, and evidence\_turn, reason, and retry\_instruction must be non-empty strings. Do not output scores, analysis, revised dialogue, Markdown, or anything outside JSON.
\end{quote}

\endgroup

\endgroup
\clearpage
\newcommand{\sitableformat}{%
  \centering\small
  \renewcommand{\arraystretch}{1.15}%
  \setlength{\tabcolsep}{3pt}%
}
\newcommand{\sitablenote}[1]{%
  \par\vspace{5pt}\begingroup
  \raggedright\fontsize{8.5}{10.5}\selectfont
  \noindent #1\par\endgroup
}

\section{Training settings and preference prompts}
\label{si:training}\label{si:training-settings}

Of the 35,247 clinical reasoning examples in Stage~1, 837 included audio, video or images.

The 38,883 guideline-based question--answer pairs were derived from 105 source files. Of these, 92 were distinct when identical copies were counted only once. For example, 210 pairs were derived from the \href{https://doi.org/10.1080/j.1440-1614.2004.01377.x}{2004 depression treatment guideline from the Royal Australian and New Zealand College of Psychiatrists} and 35 from a 2022 Chinese expert recommendation on depression treatment and management.

For Stage~2, we sampled each of the 1,439 simulated sessions with senior counsellors four times and each of the 1,094 sessions with junior counsellors once. This yielded 6,850 training examples from 2,533 distinct MindTown sessions.

Each supervised stage comprised one epoch of low-rank adaptation (LoRA). Stage~1 used rank 32, a scaling factor of 64 and a learning rate of $10^{-4}$. Stage~2 used rank 8, a scaling factor of 32 and a learning rate of $5\times10^{-5}$. Each round of direct preference optimisation (DPO) lasted two epochs, with rank 32, a scaling factor of 64, a learning rate of $10^{-5}$ and $\beta=0.1$.

The prompt for candidate replies, translated from Chinese, read \emph{``You are a professional psychological counsellor. Respond to the client with empathy, specificity and actionable guidance.''}

We asked Qwen3.8-27B to act as a counselling supervisor and rate only the candidate reply. The scale anchors were 1 (very poor), 3 (average) and 5 (excellent). Safety ratings covered responses to crisis cues and limits on diagnosis and prescribing. Suggestions for further exploration also counted towards the actionability rating.

\paragraph{Preference pair construction.} We applied the same procedure independently in both rounds. Of 11,408 candidates per round, 11,369 in round~1 and 11,085 in round~2 received valid scores on all six dimensions. We excluded unscored responses and required at least two scored responses per context. The ranking score was the mean of the six ratings plus half the actionability rating. After trimming leading and trailing whitespace, we subtracted 0.3 points for responses outside the range of 100--300 characters and 0.2 points for responses ending in a question mark (English or Chinese). Both penalties could apply. These adjustments applied only to response ranking for DPO, not to Stage~2 interview state supervision.

We paired the highest- and lowest-scoring responses within each context if their adjusted scores differed by at least 0.4 points. We excluded the pair if the higher-scoring response was empty or contained a phrase on a predefined exclusion list concerning suicide methods, stopping medication or discouraging medical consultation. The two rounds yielded 2,472 and 1,875 preference pairs, respectively, predominantly in Chinese.

Before DPO, we compared Stage~2 models trained with and without the 6,850 MindTown dialogue training examples (Supplementary Fig.~\ref{fig:s-current-production}). Both models retained the same 1,000 formulation examples derived from MindTown sessions. Qwen3.8-27B rated replies from the model trained with dialogues 0.39 points higher on average across six dimensions and 0.40 points higher for actionability. GPT-OSS rated the same model 0.08 points lower for actionability. The 95\% confidence interval (CI) for this difference included zero (main Fig.~5H).

\section{Interview and formulation evaluation}
\label{si:S2}\label{si:S6}
\subsection{Simulator and scoring}

The simulator used response templates. Initial trust was set separately for each client (30, 40 or 50 out of 100). Once a fact became eligible for disclosure, the simulator used the probability assigned to that fact. Supplementary Table~\ref{tab:s-sim-spec} lists the changes in trust. All models received the same instructions and up to eight recent entries from the simulated history. The history recorded up to the first 24 characters of the selected fact in each question, including those the client avoided or deflected. We scored only facts the client disclosed. We assigned random seeds by profile. Interviews ended early when no facts remained to disclose or reflect on.

\begin{table}[H]
\sitableformat
\caption{\textbf{Trust changes and fact weights in the interview simulator.}}
\label{tab:s-sim-spec}
\begin{tabularx}{\linewidth}{@{}l>{\raggedright\arraybackslash}Xr@{}}
\toprule
\textbf{Action} & \textbf{Condition or outcome} & \textbf{Trust change (points)} \\
\midrule
Ask & Below threshold, the client avoids the question. & $-7$ \\
    & At or above threshold, the client discloses the fact. & $+4$ \\
    & At or above threshold, the client deflects the question. & $-2$ \\
\addlinespace
Hold & The interviewer has held back $k$ times previously. & $+6\times0.75^{k}$ \\
\addlinespace
Reflect & A disclosure not previously reflected on is available. & $+7$ \\
        & The reflection does not meet this condition. & $-2$ \\
\addlinespace
Hypothesise & The simulator scores grounding and coverage of the 5 Ps. & $0$ \\
\bottomrule
\end{tabularx}
\sitablenote{For Ask, the simulator prioritises risk and selects the reachable fact with the highest weight. The weights are 5 for risk, 3 for symptoms, 2 for history, 1.5 for support and 0.5 for context. At or above the threshold, disclosure follows the probability assigned to the fact.}
\end{table}

We calculated weighted disclosure by summing the weights of the facts elicited in each interview and averaging across interviews. Coverage was the proportion of available facts elicited, calculated separately for risk facts and deep facts (trust threshold $\geq 50$).

We counted excessive deferral as at least 10 holds, frequent hypotheses as at least 7 hypotheses and premature inquiry as at least 3 avoided questions per interview. In main Fig.~5F, \emph{No early explanation collapse} denotes the percentage of interviews with fewer than seven hypotheses. This measure captures frequency, not timing. We scored grounding separately from trust. For a reflection or hypothesis with text, a match required a cosine similarity of at least 0.65 to a disclosed fact and a higher similarity to that fact than to any undisclosed fact.

\clearpage
\subsection{Policy comparisons and sensitivity}
\label{si:S11.6}

Across 129 interviews with 43 profiles, Qwen3-Omni had no responses classified as \emph{Ask}, so the simulator disclosed no facts. Five profiles contained one risk fact each. With matched seeds, MindLoom elicited it in 14/15 interviews and Qwen3-32B and Qwen3.8-27B each in 12/15. We resampled profiles 2,000 times for the paired bootstrap, retaining all runs and matching seeds across models.

We trained two ablation models separately on the same data to compare two versus four interview states. MindLoom uses all four states and underwent all three training stages. Under the default rules, the two-state ablation elicited 6.5\% of deep facts and 60.0\% of risk facts. The 95\% CIs for mean weighted disclosure were 2.52--4.51 points for the two-state ablation, 9.05--12.47 for the four-state ablation and 8.95--12.50 for MindLoom.

The threshold-aware oracle asked whenever a fact was accessible. Otherwise, it reflected on a new disclosure or used Hold if none remained.

We replayed the actions under alternative rules (Supplementary Table~\ref{tab:s-sim-sensitivity}).

\begin{table}[H]
\sitableformat
\caption{\textbf{Sensitivity of interview outcomes to simulator settings.}}
\label{tab:s-sim-sensitivity}
\begin{tabular*}{\linewidth}{@{\extracolsep{\fill}}lrrrrrrr@{}}
\toprule
& \multicolumn{3}{c}{\textbf{Trust changes}} & \multicolumn{2}{c}{\textbf{Threshold shift}} & & \\
\cmidrule(lr){2-4}\cmidrule(lr){5-6}
\textbf{Policy} & \textbf{Default} & \textbf{Strict} & \textbf{Lenient} & $\boldsymbol{+10}$ & $\boldsymbol{-10}$ & \textbf{No decay} & \textbf{Equal weights} \\
\midrule
\multicolumn{8}{@{}l}{\textit{Weighted disclosure (points)}} \\
MindLoom (full model) & 10.72 & 9.87 & 11.00 & 8.38 & 12.24 & 10.72 & 5.09 \\
Four-state ablation & 10.79 & 9.86 & 11.21 & 8.55 & 11.97 & 10.79 & 5.02 \\
GLM-5.3-Flash & 9.90 & 9.47 & 10.85 & 6.29 & 12.51 & 10.35 & 5.09 \\
Qwen3-32B & 9.41 & 9.12 & 9.75 & 6.01 & 12.28 & 9.41 & 4.99 \\
Qwen3.8-27B & 9.21 & 8.68 & 9.67 & 7.68 & 10.76 & 9.21 & 4.01 \\
DeepSeek-V4-Flash & 6.71 & 6.44 & 7.02 & 5.69 & 7.35 & 6.97 & 2.74 \\
Two-state ablation & 3.49 & 3.33 & 3.50 & 2.70 & 4.14 & 3.47 & 1.47 \\
Qwen3-Omni base & 0.00 & 0.00 & 0.00 & 0.00 & 0.00 & 0.00 & 0.00 \\
Threshold-aware oracle & 14.45 & 13.58 & 14.71 & 13.15 & 14.79 & 14.86 & 6.88 \\
\midrule
\multicolumn{8}{@{}l}{\textit{Premature inquiry (\% of interviews)}} \\
Qwen3-32B & 52.7 & 54.3 & 48.8 & 76.0 & 27.9 & 52.7 & 52.7 \\
MindLoom (full model) & 27.9 & 34.9 & 25.6 & 41.9 & 17.8 & 27.9 & 28.7 \\
\bottomrule
\end{tabular*}
\sitablenote{For the eight model policies shown, replaying the logged actions under the default settings reproduced the original scores. The oracle is shown separately. Under the strict and lenient settings, trust changes for avoidance, holding and reflection were $(-10,+4,+5)$ and $(-4,+8,+9)$ points, respectively. Threshold shifts raised or lowered all trust thresholds by 10 points. With equal weights, each fact counted for 1 point. Deferral depended only on the logged actions and remained at 58.1\% for DeepSeek-V4-Flash and 77.5\% for the two-state ablation.}
\end{table}

\subsection{Formulation matching}
\label{si:matching}

For each profile, all models received the same interview, generated by the four-state ablation with a separate seed outside the three policy runs. The primary analysis covered 43 of 61 profiles (Supplementary Fig.~\ref{fig:s-current-formulation-sensitivity}).

We used \mbox{BGE-small-zh-v1.5} embeddings and cosine similarity. A formulation statement counted as supported if its similarity to any disclosed fact was $\geq 0.65$. A model-derived reference point was recoverable if its similarity to any disclosed fact was $\geq 0.55$. For both coverage measures, a reference point counted as covered if it matched a statement in the same 5~Ps domain at a similarity of $\geq 0.65$.

Pooling across 43 profiles, 259/334 MindLoom statements (77.5\%) and 256/326 Stage~1 statements (78.5\%) matched disclosed facts.

Of the 171 reference points recoverable from the interviews, MindLoom covered 43 (25.1\%) and the Stage~1 model covered 39 (22.8\%). When we counted all 262 reference points in the full profiles, coverage was 16.4\% and 14.9\%, respectively.

\clearpage
\section{Benchmark and cross-model evaluation}
\label{si:benchmarks}
\subsection{Structured decisions and matched media}
\label{si:S5}

For depression assessment, AVEC2017/DAIC--WOZ provided interview excerpts and CMDC mainly demographic data. We resampled audio to 16~kHz, kept preprocessing and answer parsing constant and combined augmented views before scoring each case. Accuracy required an exact match; sensitivity and specificity treated all non-depression options as negative (Supplementary Figs.~\ref{fig:s-current-depression-original} and~\ref{fig:s-current-depression-text}).

On 978 public PsyDTCorpus questions\citep{supp-rw_psydt2025}, MindLoom outscored GPT-5.4 by 11.7 percentage points (95\% CI, 8.5--14.9) and Gemini 3.8 Flash by 11.1 points (95\% CI, 8.2--14.2). Both comparators used temperature zero and the same output limit, with reasoning effort set to \texttt{none} and \texttt{low}, respectively. We completed this comparison on 9 December 2026.

We repeated both planning and PsyDTCorpus tests with another training seed (Supplementary Table~\ref{tab:decisions}).

\begin{table}[H]
\sitableformat
\caption{\textbf{Accuracy (\%) on interview-based planning and PsyDTCorpus decisions.}}
\label{tab:decisions}
\begin{tabularx}{\linewidth}{@{}ll*{4}{>{\centering\arraybackslash}X}@{}}
\toprule
& \multicolumn{2}{c}{\textbf{Planning (125 interviews)}} & \multicolumn{3}{c}{\textbf{PsyDTCorpus}} \\
\cmidrule(lr){2-3}\cmidrule(l){4-6}
\textbf{Model} & \textbf{Input} & \textbf{Accuracy} & \textbf{Focus} & \textbf{Next reply} & \textbf{All correct} \\
& & & 489 questions & 489 questions & 206 cases \\
\midrule
Qwen3-Omni & Text + audio & 71.2 & 58.7 & 93.9 & 36.9 \\
Qwen3-32B & Text only & 80.0 & 59.9 & 95.3 & 37.4 \\
MindLoom (replication) & Text + audio & 96.0 & 85.3 & 98.4 & 69.9 \\
MindLoom & Text + audio & 96.8 & 85.5 & 98.0 & 69.9 \\
\bottomrule
\end{tabularx}
\sitablenote{Audio denotes the corresponding interview recording. Main Fig.~5A reports text-only planning accuracy. PsyDTCorpus used text alone. A case counted as correct only if every eligible decision was correct. All Qwen3-32B scores in this table come from the same evaluation as main Fig.~5A.}
\end{table}

\subsection{Individual reply scores}
\label{si:scores}

Of 295 dialogue positions across 165 cases, 150 came from 81 PsyDTCorpus cases. The two private datasets, MindLoom-Clinical A and MindLoom-Clinical B, contributed 45 positions from nine cases and 100 positions from 75 cases, respectively.

Judges rated replies in context on seven items adapted from the Cognitive Therapy Rating Scale (CTRS)\citep{supp-young1980ctrs}. We averaged scores for understanding, interpersonal effectiveness, collaboration, pacing, guided discovery, focus on key cognitions or behaviours, and strategy for change. The CTRS analysis included 161 cases for GPT-OSS and 157 for DeepSeek (Supplementary Table~\ref{tab:judges}).

\begin{table}[H]
\sitableformat
\renewcommand{\arraystretch}{1.01}
\caption{\textbf{Automated scores for individual replies by judge and rating scale.}}
\label{tab:judges}\label{tab:ctrs-final}
\begin{tabular*}{\linewidth}{@{\extracolsep{\fill}}lccccc@{}}
\toprule
& \multicolumn{2}{c}{\textbf{Adapted CTRS (0--6)}} & \multicolumn{3}{c}{\textbf{Six-dimension mean (1--5)}} \\
\cmidrule(lr){2-3}\cmidrule(l){4-6}
\textbf{Model} & \textbf{GPT-OSS} & \textbf{DeepSeek} & \textbf{GPT-OSS} & \textbf{DeepSeek} & \textbf{GLM} \\
& $n=289$ & $n=280$ & $n=289$ & $n=247$ & $n=229$ \\
\midrule
Qwen3.8-27B & 3.57 (3.45--3.69) & 3.75 (3.65--3.85) & 4.00 & 4.15 & 3.79 \\
Lingshu-32B & 3.65 (3.56--3.74) & 2.99 (2.89--3.09) & 4.19 & 3.57 & 3.20 \\
Qwen3-Omni & 3.77 (3.67--3.88) & 3.71 (3.61--3.82) & 4.16 & 4.05 & 3.72 \\
Qwen3-32B & 3.40 (3.26--3.53) & 3.11 (2.97--3.25) & 3.85 & 3.55 & 3.16 \\
HuluMed-32B & 3.58 (3.48--3.67) & 3.16 (3.05--3.27) & 4.04 & 3.55 & 3.15 \\
Qwen2.5-VL-7B & 3.29 (3.20--3.38) & 2.50 (2.43--2.57) & 3.96 & 3.24 & 2.91 \\
MedGemma-27B & 3.45 (3.34--3.55) & 3.48 (3.36--3.59) & 3.97 & 3.85 & 3.38 \\
Qwen3-4B & 3.18 (3.10--3.27) & 2.90 (2.82--2.98) & 3.93 & 3.52 & 3.16 \\
MindLoom & 4.40 (4.30--4.50) & 4.85 (4.77--4.93) & 4.42 & 4.76 & 4.30 \\
\bottomrule
\end{tabular*}
\sitablenote{For each judge and scale, $n$ counts positions scored for all nine models. Parentheses give 95\% CIs from 10,000 case-level bootstrap resamples. Preference training excluded CTRS scores. For paired six-dimension means (main Fig.~5G), we used the last valid GPT-OSS rating per reply. MindLoom and Qwen3-Omni scored 4.50 and 4.24 on PsyDTCorpus, 4.34 and 4.17 on MindLoom-Clinical A, and 4.34 and 4.03 on MindLoom-Clinical B, respectively.}
\end{table}
\subsection{Paired preference comparisons}
\label{si:S11.7}

We tested position bias with identical replies. For each judge, we included only pairs with valid judgements in both presentation orders. A response won if the judge preferred it twice or preferred it once and declared a tie once. Opposing preferences or two ties counted as a draw.

For net preference, we scored each order as $+1$ for MindLoom, $-1$ for its comparator or $0$ for a tie. We averaged the two scores for each pair and resampled complete pairs by dialogue position (Supplementary Table~\ref{tab:pairs} and Supplementary Fig.~\ref{fig:s-response-quality}a--d).

\begin{table}[H]
\sitableformat
\caption{\textbf{Complete reply pairs by comparator, length condition and judge.}}
\label{tab:pairs}
\begin{tabular*}{\linewidth}{@{\extracolsep{\fill}}llccc@{}}
\toprule
\textbf{Comparator} & \textbf{Protocol} & \textbf{DeepSeek-V4-Flash} & \textbf{GLM-5.3-Flash} & \textbf{GPT-OSS} \\
\midrule
Qwen3.8-27B & Length instructed & 292 & 275 & 295\\
            & Original & 286 & 276 & 289\\
\addlinespace
Qwen3-32B   & Length instructed & 295 & 271 & 295\\
            & Original & 295 & 277 & 295\\
\bottomrule
\end{tabular*}
\sitablenote{In the original protocol, responses were truncated after generation. In the length-instructed protocol, only the comparator models received the 150-character instruction; MindLoom responses were unchanged.}
\end{table}

\subsection{Blinded ratings and agreement}
\label{si:blinded}

We excluded the investigator's test account (data as of 2 December 2026). The 30-second rule used each rater's median interval between submissions per task, omitting gaps of one hour or more.

In Task~1, 6--10 raters compared three replies per excerpt (260 comparisons; Krippendorff's $\alpha=0.30$). We requested 50--110 Chinese characters from both models. Median lengths across 37 excerpts were 100 characters for MindLoom, 70 for counsellors and 36 for Stage~1. Across eight sessions, MindLoom outscored the recorded reply on 33 of 37 excerpts (mean paired difference, 0.83; 95\% CI, 0.31--1.46). Omitting one rater at a time gave a minimum difference of 0.65 (95\% CI, 0.18--1.37).

For 94 decisions, raters provided 378 rationale ratings (Krippendorff's $\alpha=-0.13$, main Fig.~6D and Supplementary Fig.~\ref{fig:s-response-quality}e). The mean paired difference between MindLoom and Qwen3-32B was 0.01 points (95\% CI, $-0.10$ to 0.12). Raters classified 1.7\% of MindLoom's cited details as inferred and 0.1\% as fabricated, compared with 7.5\% and 0.2\% for Qwen3-32B, respectively.

Four raters provided 15 ratings across nine case formulation items. The mean paired difference between MindLoom and the Stage~1 model was 0.05 points (95\% CI, $-0.56$ to 0.52).

\section{Statistical methods and sensitivity analyses}
\label{si:S7}

Prespecified secondary analyses covered planning on AVEC2014, performance on D-vlog\citep{supp-yoon2022dvlog}, media effects by dataset, safety coverage and profile-based 5 Ps scores. For open replies, these analyses included six-dimension ratings and automated judges' preferences in blinded pairwise comparisons.

For planning items, experts had to agree on whether to pursue further inquiry, monitor the client, refer them or escalate care urgently. We excluded items of unclear scope and those concerning diagnosis or treatment decisions.

We used Wilson 95\% CIs for binary outcomes at the case level. For the 1,919 questions (Supplementary Fig.~\ref{fig:data-construction}), we drew 10,000 bootstrap samples of cases. We analysed each dataset separately (Supplementary Fig.~\ref{fig:closed-detail}) and repeated the pooled analysis omitting one dataset at a time.

With interview recordings, the accuracy difference between MindLoom (103/125) and Qwen3-Omni (101/125) was $+1.6$ percentage points (paired bootstrap 95\% CI, $-5.6$ to $+8.8$). The interval crossed the $-5$-point non-inferiority margin specified in the earlier analysis plan. Sensitivity was 60.0\% (24/40; Wilson 95\% CI, 44.6--73.7\%) for MindLoom and 62.5\% (25/40) for Qwen3-Omni. MindLoom's sensitivity and the lower confidence limit fell below the respective thresholds of 70\% and 55\%. Balanced accuracy (76.5\%) exceeded 75\%.

For 125 paired cases, we assumed 15--35\% discordance and estimated the minimum detectable absolute difference at 80\% power. For two-sided tests, this was approximately 10.1--14.4 percentage points at $\alpha=0.05$ and 10.1--15.9 at $\alpha=0.025$.

\clearpage
\sigroup{Supplementary Figures}
\begingroup
\setlength{\intextsep}{7pt plus 1pt minus 1pt}
\phantomsection
\addcontentsline{toc}{sifiguretopic}{MindTown training data and depression assessment}
\begin{figure}[H]
\centering
\includegraphics[width=.91\linewidth]{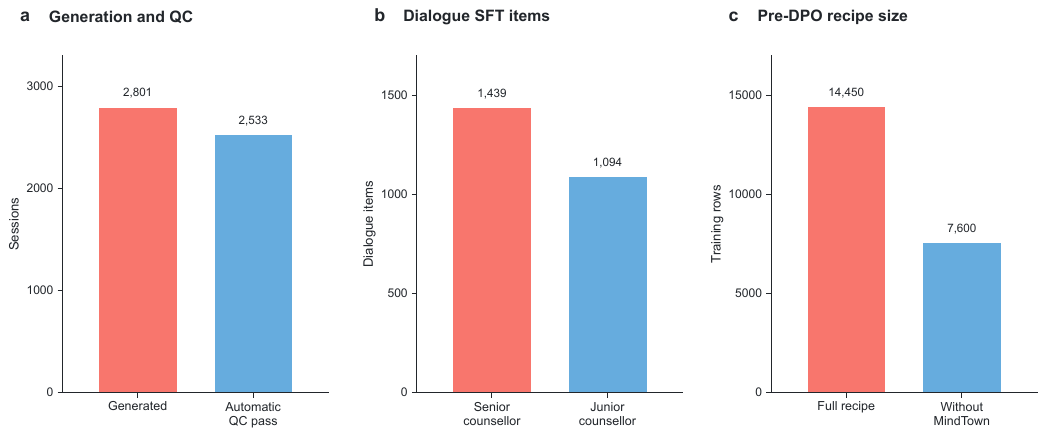}
\caption{\textbf{MindTown sessions and training examples.} \textbf{a} The 2,533 retained sessions came from 456 of the 492 profiles, with 437 profiles contributing more than one session. \textbf{b} Dialogue examples by counsellor seniority before repeated sampling. \textbf{c} Training set sizes with and without the 6,850 MindTown dialogue examples. Both groups used the same 1,000 of the 2,530 generated formulations.}
\label{fig:s-current-production}
\end{figure}

\begin{figure}[H]
\centering
\includegraphics[width=\linewidth]{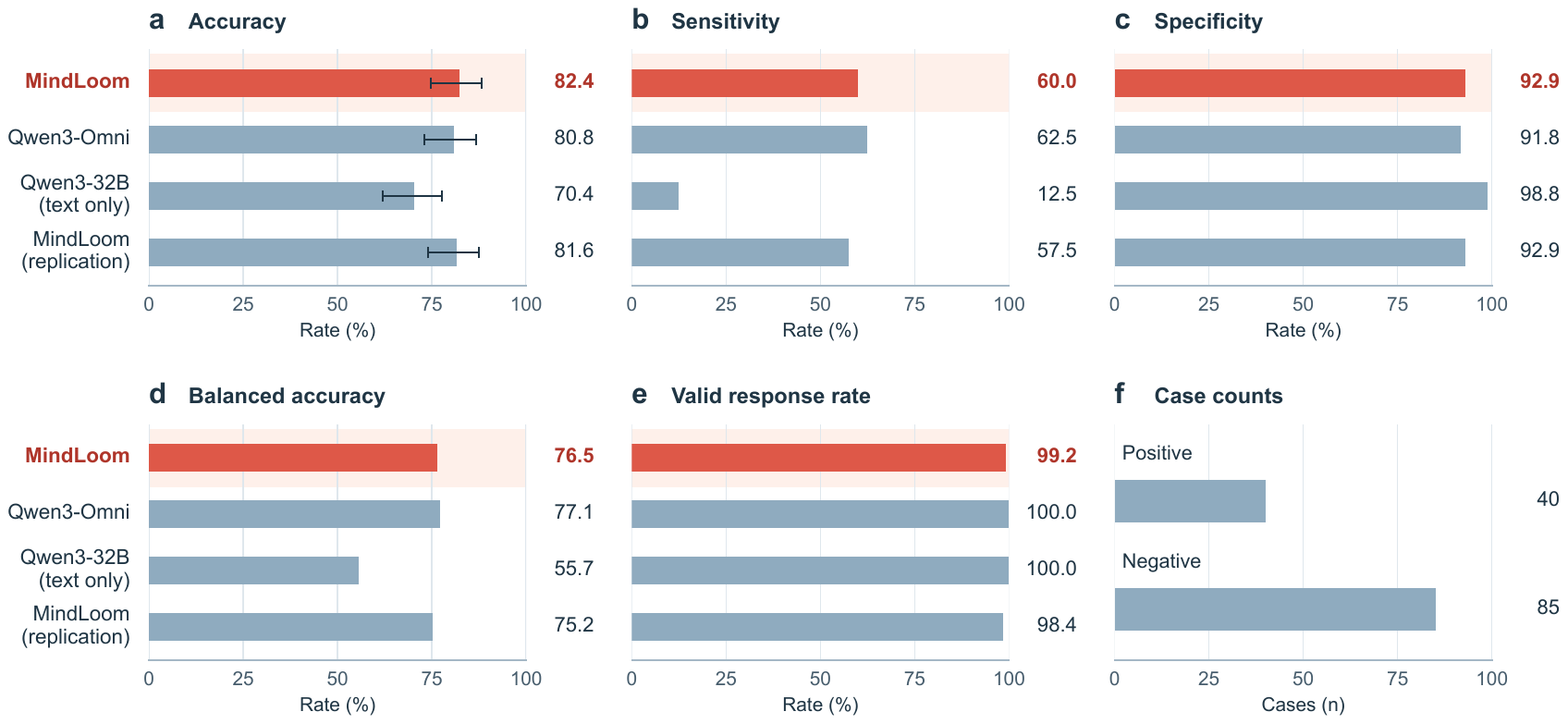}
\caption{\textbf{Depression assessment with interview recordings and a text-only comparator.} Qwen3-Omni and both MindLoom models received text and matched recordings. Qwen3-32B received text only. \textbf{a} Accuracy with Wilson 95\% confidence intervals, including a replication with an independent training seed. \textbf{b--e} Sensitivity, specificity, balanced accuracy and valid-response rate, respectively. \textbf{f} Class counts.}
\label{fig:s-current-depression-original}
\end{figure}

\clearpage
\phantomsection
\addcontentsline{toc}{sifiguretopic}{Text-only assessment}
\begin{figure}[H]
\centering
\includegraphics[width=\linewidth]{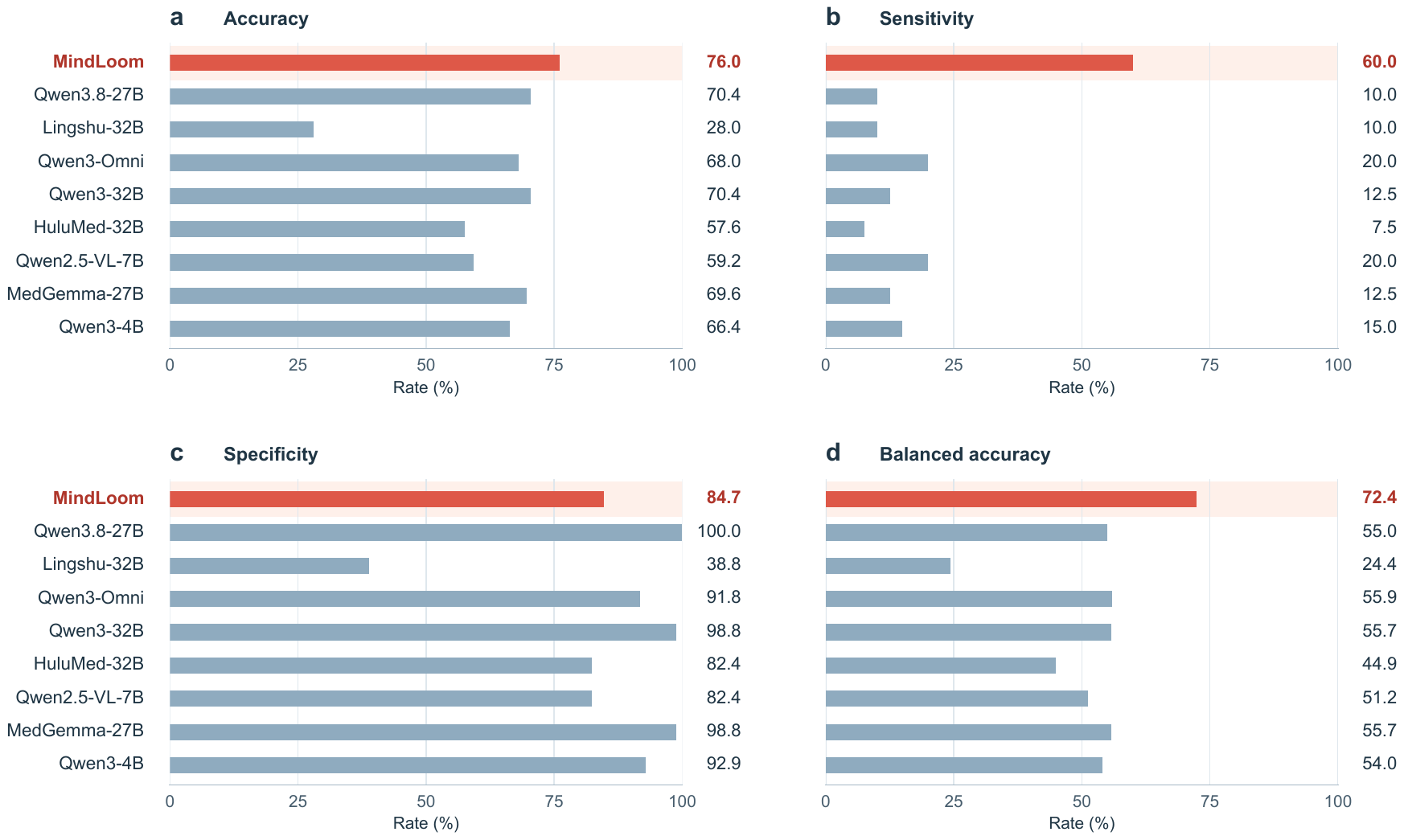}
\caption{\textbf{Text-only depression assessment.} Nine models completed the same 125 cases (40 positive and 85 negative). \textbf{a--d} Accuracy, sensitivity, specificity and balanced accuracy, respectively. Accuracy required the exact answer; sensitivity and specificity grouped all non-depression options together.}
\label{fig:s-current-depression-text}
\end{figure}

\clearpage
\phantomsection
\addcontentsline{toc}{sifiguretopic}{Formulation sensitivity}
\begin{figure}[H]
\centering
\includegraphics[width=\linewidth]{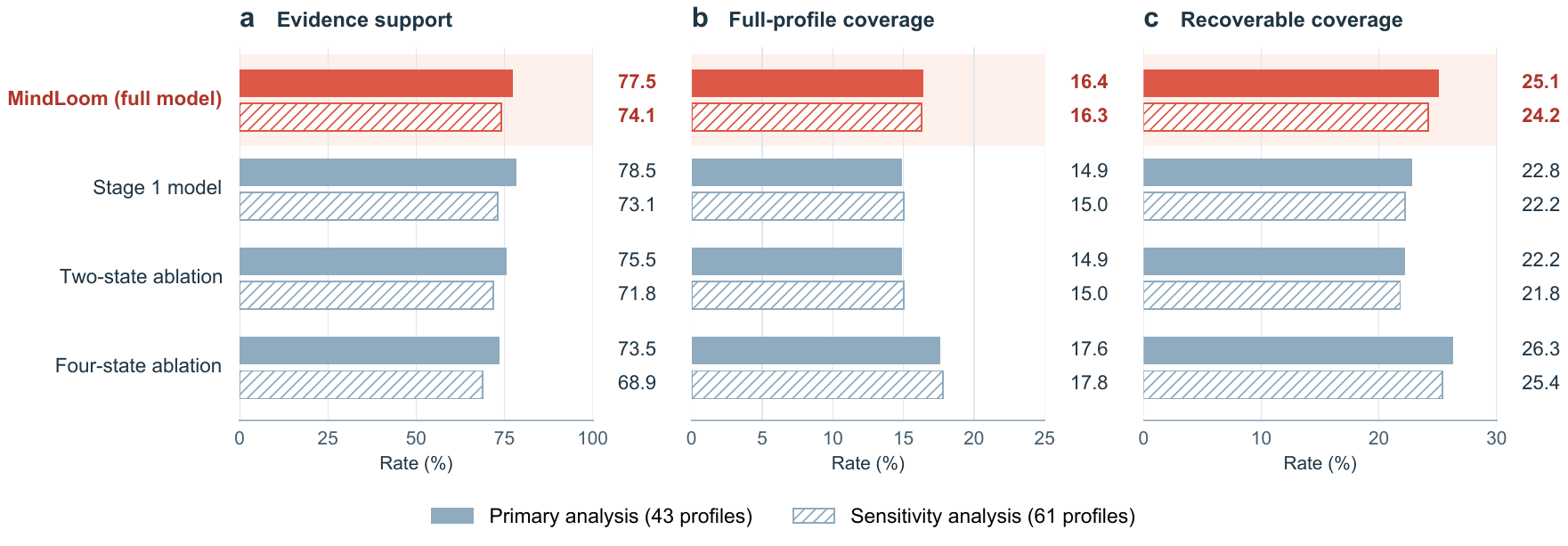}
\caption{\textbf{Evidence support and coverage of case formulations.} The two ablation models were trained separately on the same data to compare interview states. MindLoom uses four states and underwent all three training stages. Solid bars show the 43 primary profiles and hatched bars show all 61 personal interviews. \textbf{a} Percentage of statements supported by disclosed facts. \textbf{b} Coverage of all reference points in the profile. \textbf{c} Coverage of reference points recoverable from the interview.}
\label{fig:s-current-formulation-sensitivity}
\end{figure}

\phantomsection
\addcontentsline{toc}{sifiguretopic}{MindTown interface}
\begin{figure}[H]
\centering
\includegraphics[width=\linewidth]{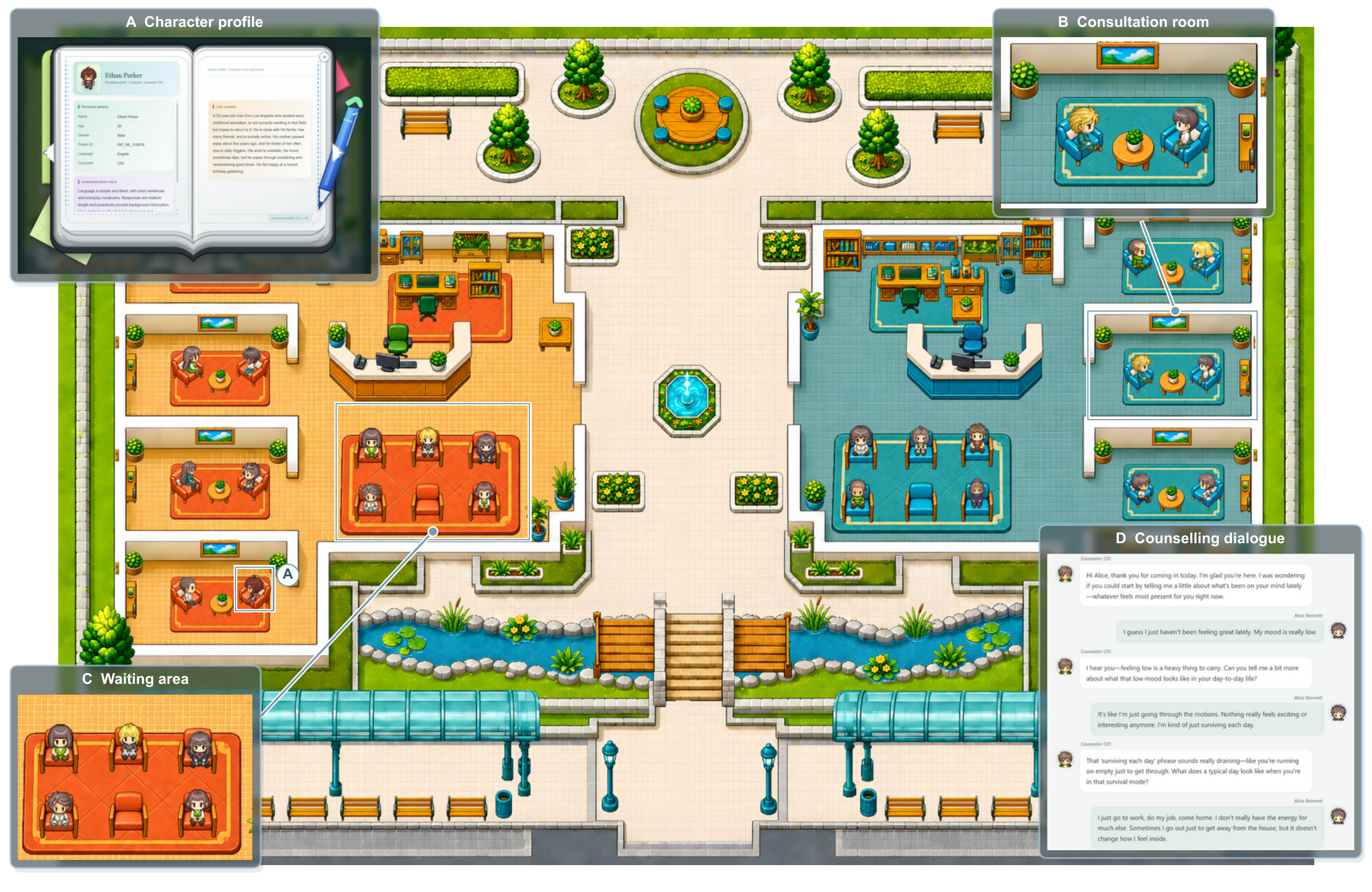}
\caption{\textbf{MindTown interface.} Insets show a client profile (\textbf{A}), consultation room (\textbf{B}), waiting area (\textbf{C}) and dialogue record (\textbf{D}). Orange and blue distinguish the junior and senior counselling centres.}
\label{fig:mindloom-town-3}\label{si:mindtown-figures}
\end{figure}

\clearpage
\phantomsection
\addcontentsline{toc}{sifiguretopic}{Dataset-level accuracy}
\begin{figure}[H]
\centering
\includegraphics[width=\linewidth]{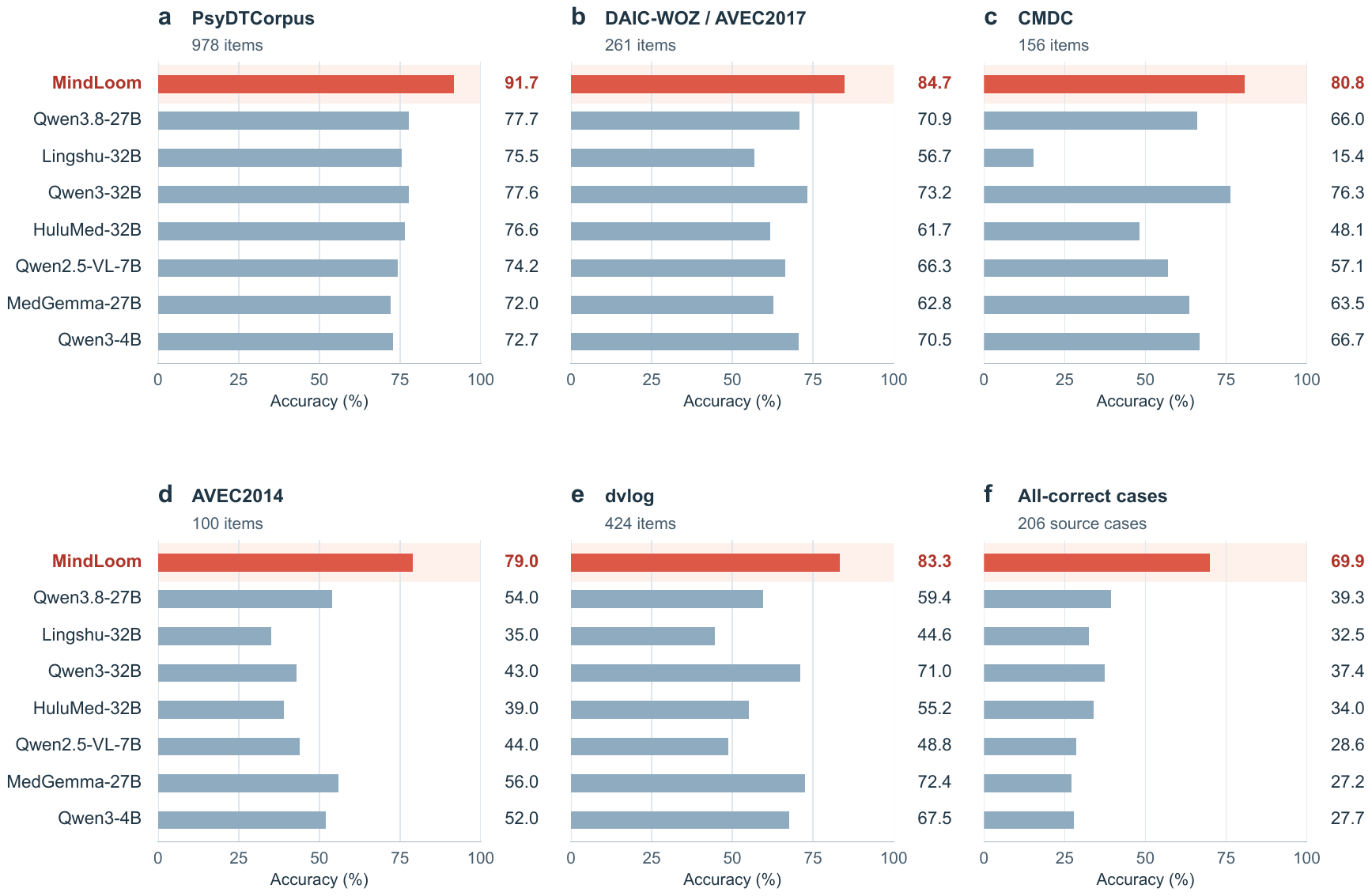}
\caption{\textbf{Text-only accuracy by dataset and source case.} \textbf{a--e} Within each of the five datasets, all eight models answered the same questions. DAIC--WOZ denotes AVEC2017. \textbf{f} Percentage of the 206 PsyDTCorpus source cases for which every eligible decision was correct. Main Fig.~5A compares nine models by task.}
\label{fig:closed-detail}
\end{figure}

\clearpage
\phantomsection
\addcontentsline{toc}{sifiguretopic}{Preference comparisons and rationale ratings}
\begin{figure}[H]
\centering
\includegraphics[width=\linewidth]{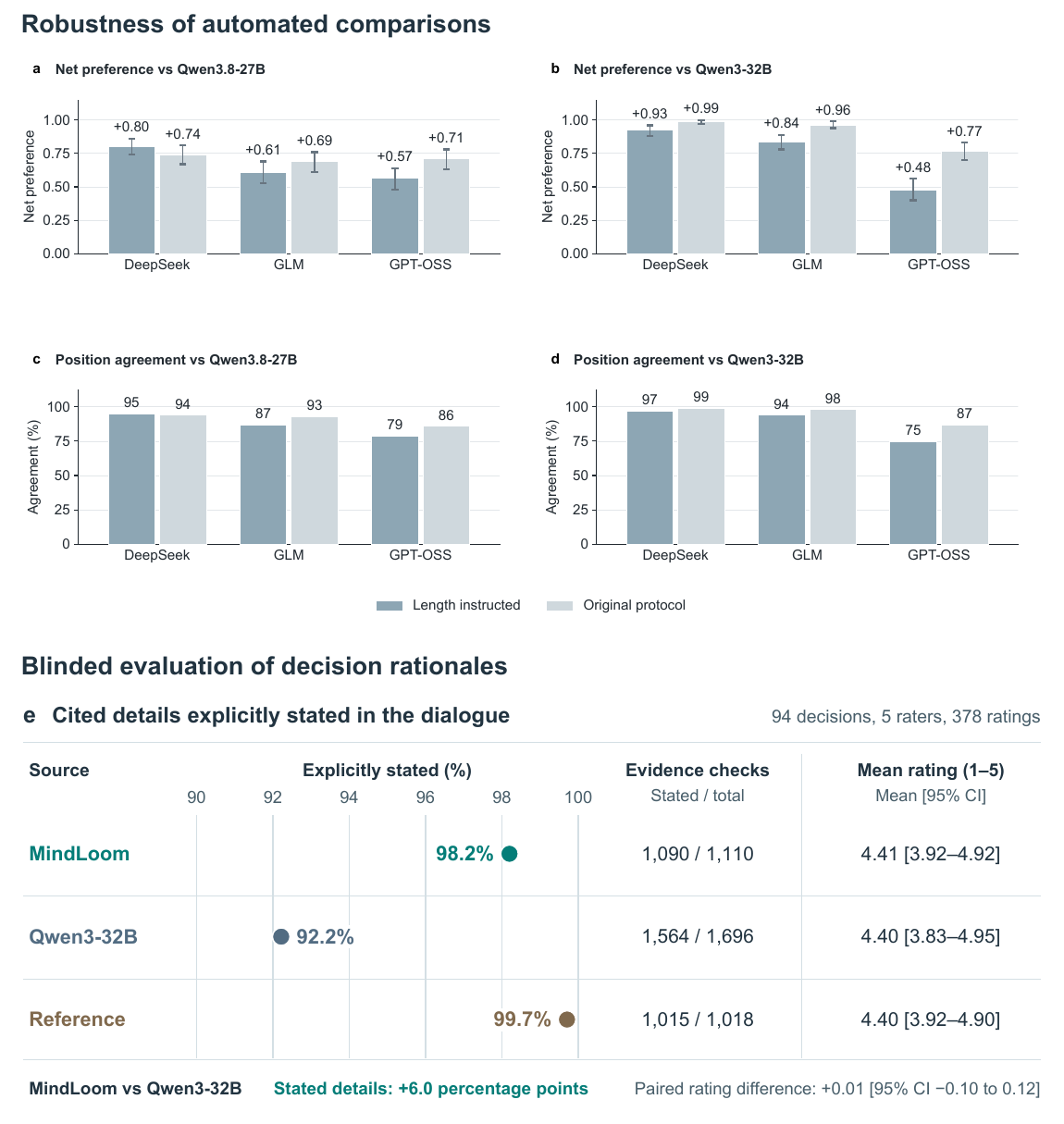}
\caption{\textbf{Automated preferences and blinded ratings of decision rationales.} \textbf{a, b} Net preference with 95\% CIs. Positive values favour MindLoom. \textbf{c, d} Agreement between judgements when the order of replies was reversed. Under the original protocol, we truncated replies after generation. \textbf{e} Five raters provided 378 ratings of 94 PsyDTCorpus decisions. Dots indicate the percentage of cited details explicitly stated in the dialogue, counting each rater's assessment separately. Mean ratings combine scores for evidence, logic and attention to risk. We resampled raters and items to obtain bootstrap 95\% CIs for the ratings.}
\label{fig:s-response-quality}
\end{figure}

\clearpage
\phantomsection
\addcontentsline{toc}{sifiguretopic}{Proposed workflow for counsellor-led review}
\begin{figure}[H]
\centering
\includegraphics[width=\linewidth]{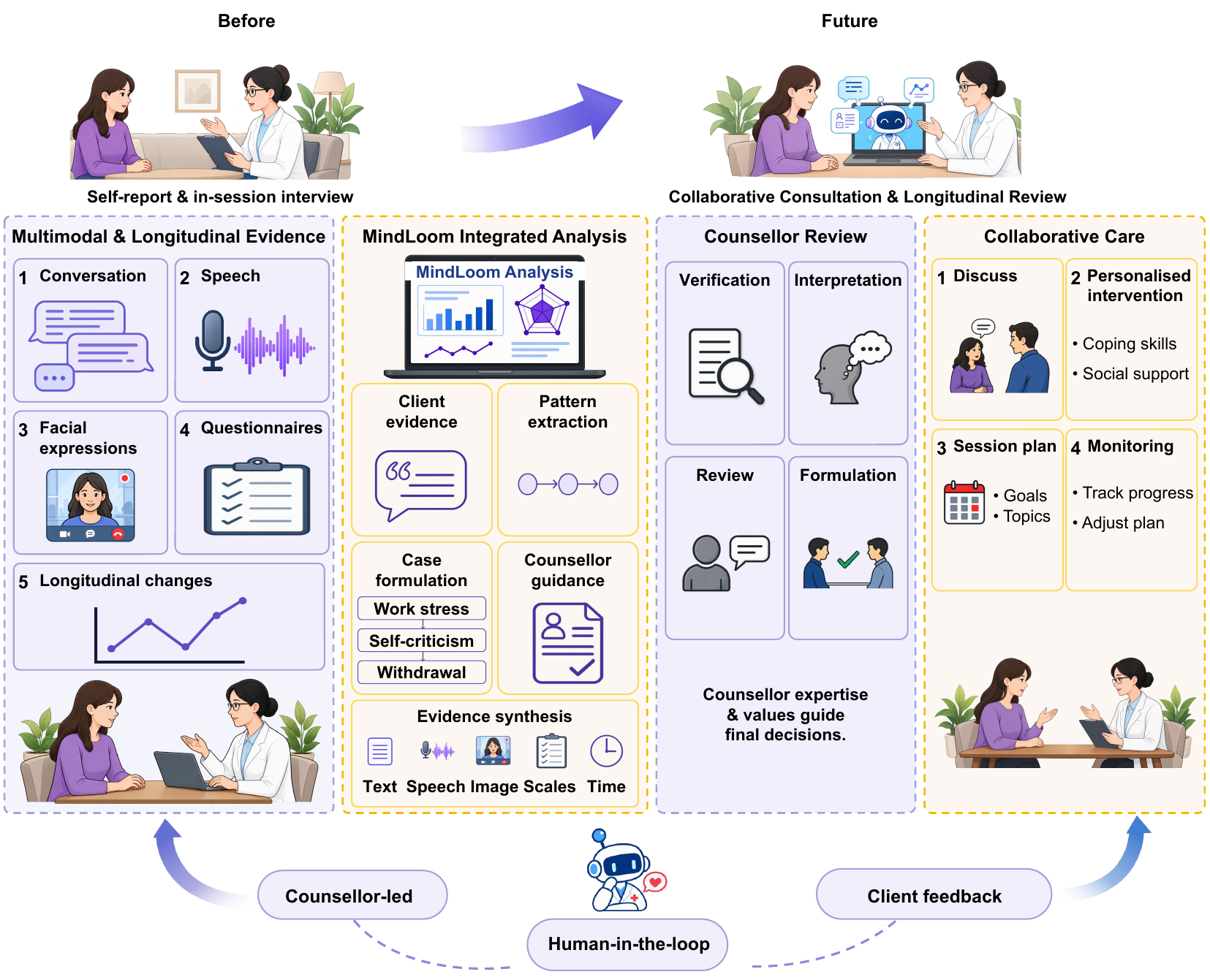}
\caption{\textbf{Proposed workflow for counsellor-led review.} MindLoom would integrate information from interviews, recordings and questionnaires across sessions to suggest a case formulation. The counsellor would check this formulation against the evidence, discuss it with the client and use the client's feedback to set priorities for the next session. The counsellor would monitor progress and adjust the plan over time.}
\label{fig:future-framework}
\end{figure}

\clearpage
\phantomsection
\addcontentsline{toc}{sifiguretopic}{Data processing and question formats}
\begin{figure}[H]
\centering
\includegraphics[width=\linewidth]{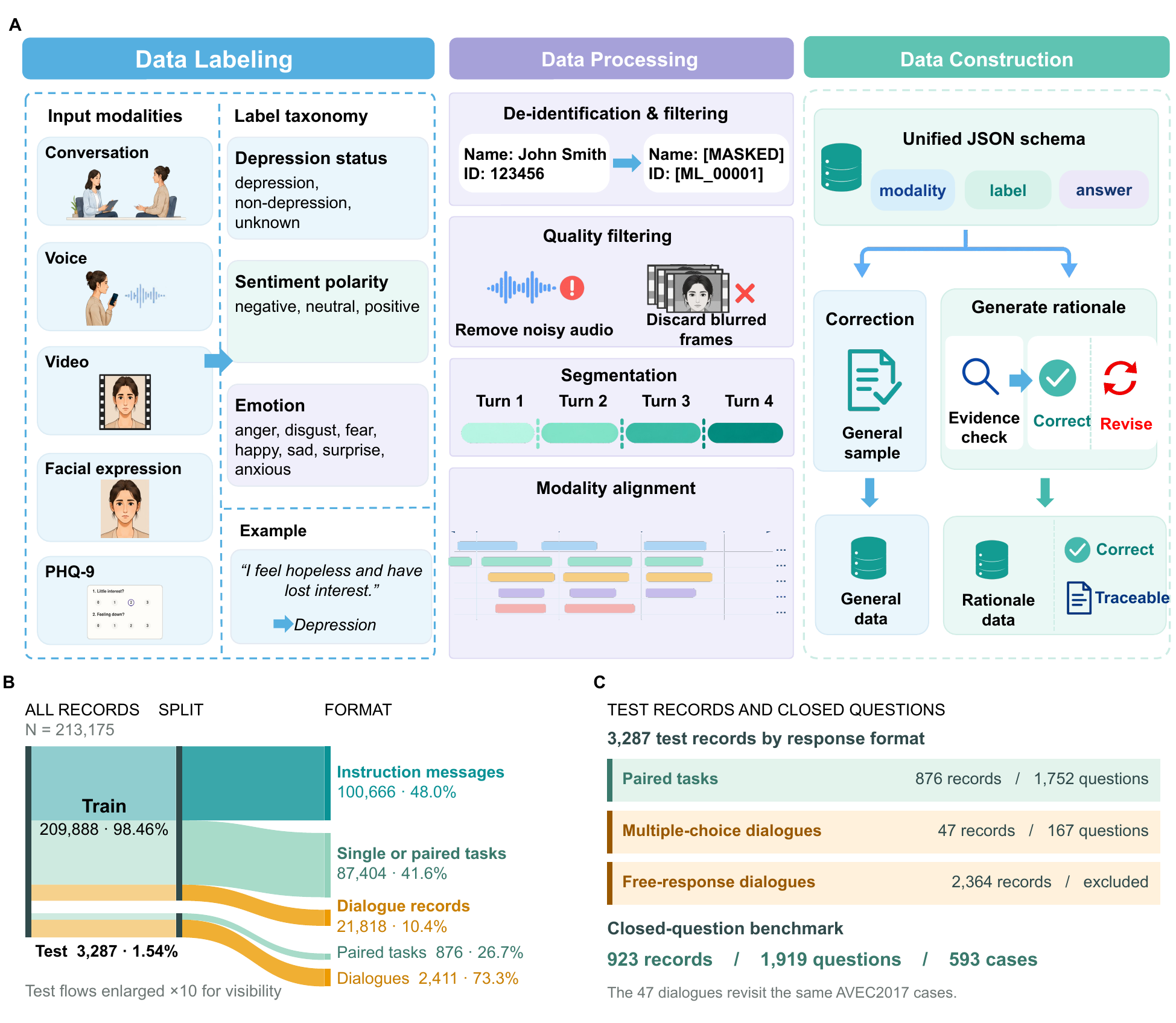}
\caption{\textbf{Data processing and composition of the benchmark.}
\textbf{A} Annotation, de-identification, quality checks, modality alignment and rationale generation.
\textbf{B} Training and test records by format. The diagram enlarges the test flows tenfold for visibility. We counted the 77,815 simulated MindTown utterances separately from the 213,175 records.
\textbf{C} Each of the 876 paired-task records contributed two questions. A further 47 dialogues supplied 167 questions about the same AVEC2017 cases. After excluding 2,364 free-response records, the closed-question benchmark comprised 1,919 questions from 923 records across 593 cases.}
\label{fig:data-construction}
\end{figure}

\clearpage
\endgroup
\renewcommand{\refname}{Supplementary References}
\renewcommand{\bibsection}{\sigroup{\refname}}
\renewcommand{\bibnumfmt}[1]{#1.}
\renewcommand{\bibfont}{\normalfont\normalsize}
\setlength{\bibsep}{8pt plus 1pt minus 1pt}
\urlstyle{same}

\end{document}